\documentclass[twoside,11pt]{article}
\usepackage[preprint]{jmlr2e}
\let\proof\relax
\makeatletter
\@for\@envname:=theorem,lemma,proposition,remark,corollary,definition,conjecture,example\do{%
  \expandafter\let\csname\@envname\endcsname\relax
  \expandafter\let\csname end\@envname\endcsname\relax}
\let\c@theorem\relax 
\makeatother
\usepackage{amsmath,amsthm}
\usepackage{xcolor,booktabs,enumitem}
\usepackage{microtype}
\usepackage{algorithm,algpseudocode}

\theoremstyle{plain}
\newtheorem{theorem}{Theorem}[section]
\counterwithin{table}{section}
\newtheorem{lemma}[theorem]{Lemma}
\newtheorem{proposition}[theorem]{Proposition}
\newtheorem{corollary}[theorem]{Corollary}
\newtheorem{conjecture}[theorem]{Conjecture}
\newtheorem{fact}[theorem]{Fact}
\theoremstyle{definition}
\newtheorem{definition}[theorem]{Definition}

\theoremstyle{remark}
\newtheorem{remark}[theorem]{Remark}
\DeclareMathOperator{\Var}{Var}
\DeclareMathOperator{\Cov}{Cov}
\newcommand{\1}{\mathbf 1}
\newcommand{\Rbar}{\bar{\mathbb R}}
\newcommand{\AP}{\mathrm{AP}}

\ShortHeadings{Statistical Views on Average Precision}{Jiang}
\firstpageno{1}

\begin{document}

\title{Statistical Views on Average Precision:\\ Confidence Intervals and Test-Set Sizes}

\author{\name Wenxin Jiang \email wjiang@northwestern.edu \\
       \addr Department of Statistics and Data Science\\
       Northwestern University\\
       Evanston, IL 60208, USA}

\maketitle

\begin{abstract}%
Average precision, the area under the precision--recall curve, is routinely reported for scoring classifiers, usually
without a measure of uncertainty. We view the value computed by software such as scikit-learn as the
plug-in estimator of a functional of the joint distribution of score and label.
This view gives three tools. \emph{Confidence intervals:} under
continuity of the score and a prevalence strictly between $0$ and $1$, the estimator is asymptotically normal with an explicit influence function, and the plug-in interval has asymptotic coverage
$1-\alpha$. \emph{Test-set sizes:} for an i.i.d.\ test set, $0.4\,\{\Phi^{-1}(1-\alpha/2)/\varepsilon\}^2$ expected positives give
half-width at most $1.19\,\varepsilon$ for every distribution; no
such rule exists in the sample size $n$ alone, because the variance grows like $1/\pi$ as the prevalence $\pi\to0$.
\emph{Computation:} the standard error costs $O(n\log n)$ operations, 250--800 times faster than a bootstrap with $1000$
replications. The theory is new for average precision with continuous scores. The functional is not Hadamard differentiable;
we truncate at a small recall level and let the level go to zero. For the
worst-case factor $\Psi_1=\sup(\pi\times\text{variance})$ we prove $0.3537\le\Psi_1\le9/16$ and conjecture $\Psi_1<0.40$. In simulations the intervals cover $94.3$--$95.3\%$ at the planned sizes; a bank telemarketing example illustrates the rule.
\end{abstract}


\tableofcontents

\section{Introduction}
A scoring classifier ranks cases by a score $S$; each case has a label $Z$, with $Z=1$ for a positive
and $Z=0$ for a negative. The quality of the ranking is often summarized by the area
under the precision--recall curve, or average precision. A popular Python package computes this metric: the function
\texttt{average\_precision\_score} of scikit-learn (Pedregosa et al.\ 2011). It is routinely reported from a test or
validation set, often with no measure of uncertainty, sometimes with a bootstrap interval. Three
questions are rarely asked:
\begin{itemize}[nosep]
\item how can a valid confidence interval for average precision be computed from the test set, quickly?
\item how many cases are needed, before the test set is collected, to estimate average precision to a given precision?
\item what do the answers depend on?
\end{itemize}
They matter most when positives are rare, as in fraud detection, medical screening and direct
marketing. There the precision--recall curve is preferred to the ROC curve (Davis and Goadrich 2006) because precision depends on the prevalence and
shows how many flagged cases are real; average precision averages it over the scarce positives, and so it is
correspondingly noisy.

Jiang and Yuan (2026) answered these questions for $F_\beta$ and related metrics computed at a
fixed classification rule. They derived asymptotic variances, which give confidence intervals, and they bounded the
worst case of the variance to obtain sample-size factors. For $F_\beta$ the natural scale turned out to be the
expected number of positives $nEZ$, not $n$.

\begin{figure}[ht]\centering
\includegraphics[width=\textwidth]{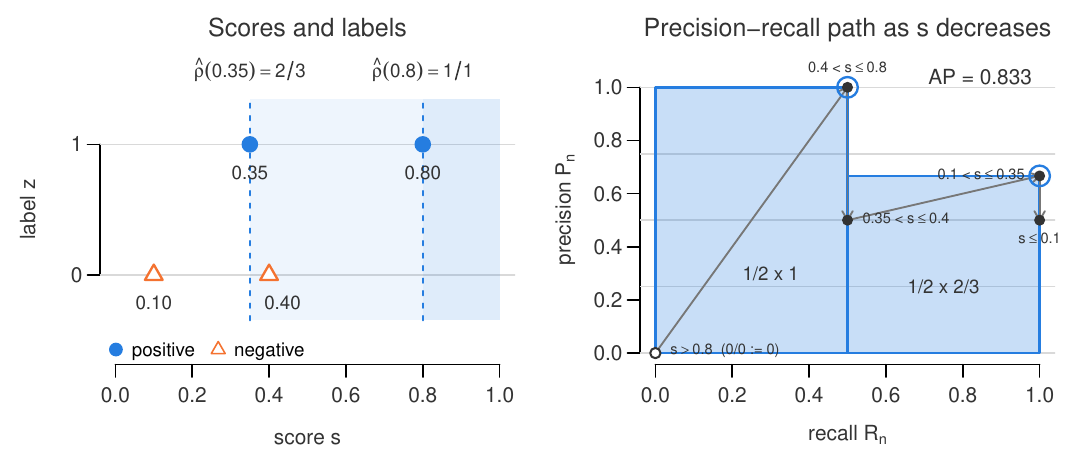}
\caption{The example in the documentation of \texttt{average\_precision\_score} of scikit-learn: labels $(0,0,1,1)$, scores
$(0.1,0.4,0.35,0.8)$. Left: the cases on the score axis; the flagged sets $S\ge0.35$ and $S\ge0.8$ are shaded, and
$\widehat\rho(0.35)=2/3$, $\widehat\rho(0.8)=1/1$ are the precisions at the two positives. Right: the path of
$(R(s),P(s))$, the recall and precision when the cases with $S\ge s$ are flagged, traced by the arrows as $s$ decreases;
each point is labelled by its range of $s$. For $s>0.8$ nothing is flagged, and $P=0/0$ is set to $0$ (hollow point;
scikit-learn plots $1$); no positive is read there, so it carries no area. Average precision reads the precision of each positive at its own score
(circled), after that positive has entered the flagged set. The shaded rectangles have areas $\tfrac12\times1$ and $\tfrac12\times\tfrac23$, so
$\widehat{\mathrm{AP}}=\sum_n(R_n-R_{n-1})P_n=0.833$. The negatives, at $t=0.4$ and $0.1$, add points but no area, because their recall
increment is $0$.}\label{fig:sk}
\end{figure}

\paragraph{Average precision as a functional of a distribution function.} In software, average
precision is computed from a sample $(S_i,Z_i)$, $i=1,\dots,n$, with $n_1=\sum_iZ_i$ positives, as
\[
  \widehat{\mathrm{AP}}=\sum_n(R_n-R_{n-1})P_n,\qquad
  P_n=\frac{\sum_iZ_i\1(S_i\ge t_n)}{\sum_i\1(S_i\ge t_n)},\qquad R_n=\frac{\sum_iZ_i\1(S_i\ge t_n)}{n_1},
\]
where $t_1>t_2>\cdots$ are the distinct scores in the sample and $R_0=0$. So $P_n$ and $R_n$ are the precision and the
recall when the cases with $S\ge t_n$ are flagged; this is how \texttt{average\_precision\_score} computes it. In the example of its
documentation\footnote{\url{https://scikit-learn.org/1.2/modules/generated/sklearn.metrics.average_precision_score.html}
(version 1.2), section ``Examples''.}, the labels are $(0,0,1,1)$
and the scores $(0.1,0.4,0.35,0.8)$. The positives, scored $0.8$ and $0.35$, have precisions $1/1$ and $2/3$, and
$\widehat{\mathrm{AP}}=(1+2/3)/2=0.833$ (Figure~\ref{fig:sk}). In general, $R_n-R_{n-1}$ is the share of the positives
that are scored $t_n$, and $P_n=\widehat\rho(t_n)$, where
$\widehat\rho(s)=\sum_jZ_j\1(S_j\ge s)/\sum_j\1(S_j\ge s)$ is the share of positives among the cases scored at least $s$. So
\[
  \widehat{\mathrm{AP}}=\frac1{n_1}\sum_{i:Z_i=1}\widehat\rho(S_i),
\]
the precision at each positive's own score, averaged over the positives. Let $\pi=P(Z=1)$ be the
prevalence, and $F_1$ and $F$ the cdfs of the positives' scores and of all scores. For continuous cdfs
the target is
\[
  \mathrm{AP}=\int\frac{\pi\{1-F_1(s-)\}}{1-F(s-)}\,dF_1(s),
\]
the precision $P(Z=1\mid S\ge s)=\pi\{1-F_1(s-)\}/\{1-F(s-)\}$ averaged over the positives' scores; the left limits
change nothing then, but with them, replacing $\pi$, $F_1$ and $F$ by their empirical versions gives exactly
$\widehat{\mathrm{AP}}$. So $\widehat{\mathrm{AP}}$ is the plug-in estimator of a functional of the joint distribution of score and
label, and its standard error comes from linearizing that functional: the delta method, applied in
function space. The difficulty is at the top scores. There the denominator $1-F(s-)$ tends to $0$,
the precision is estimated from few cases, and the functional is not Hadamard differentiable in the
sup norm. We truncate at a small recall level, apply the functional delta method to the truncated
functional, and show that the difference is negligible.

\paragraph{Related work.}
\emph{Evaluating learned models.} In machine learning, the statistics of evaluation have focused on
tests for comparing learning algorithms (Dietterich 1998) and on the variance of cross-validation
estimates (Bengio and Grandvalet 2004), where the variability of training matters. Here the
scoring rule is fixed, as when a trained model is assessed on a held-out test set, and the
question is how large that set must be.

\emph{Precision--recall.} Clémençon and Vayatis (2009) proved strong consistency and a strong
approximation (hence asymptotic normality) of the empirical precision--recall curve, uniformly
over recall levels in $[c,1-c]$, for a fixed $c\in(0,\tfrac12)$. They do not treat the area under the curve, worst cases, or sample size. Boyd, Eng and
Page (2013) study the area under the precision--recall curve with methods including bootstrap intervals, by
simulation. They do not derive its asymptotic variance.

\emph{Functional delta method.} The functional delta method (van der Vaart and Wellner 1996) has
been applied to ROC curves, for example by Feng, Hong and Nekipelov (2024), and to LIFT measures at a
fixed depth by Jiang and Zhao (2015).

{\em Average precision (AP).} Zhang and Su (2012) considered the null distribution of the estimated AP when score and label are independent.
Yuan, Su and Zhu (2015) proposed a delta-method standard error for the estimated AP, from a multinomial model on the observed score values;
it is justified when the scores take finitely many fixed values. Our method is not considered as superseding their findings but rather
complementary. We provide an asymptotic theory of the untruncated average precision for continuous scores, where the number of distinct
values grows with $n$, and the worst-case variance bounds for it for sample size planning.

\paragraph{Contributions.}
\begin{enumerate}
\item \emph{Confidence intervals} (Theorem~\ref{thm:auprc} and Corollary~\ref{cor:ci}). The interval
  $\widehat{\mathrm{AP}}\pm z_{\alpha/2}\widehat\sigma/\sqrt n$, with $\widehat\sigma$ the plug-in standard deviation of an explicit two-term influence function, has
  asymptotic coverage $1-\alpha$ under continuity of the score and $0<\pi<1$ alone; no density or smoothness condition is needed.
\item \emph{Sample-size planning} (Corollary~\ref{cor:ap-planning}). The rule $nEZ\ge0.4\,(z_{\alpha/2}/\varepsilon)^2$ gives asymptotic confidence intervals with
  coverage probability $1-\alpha$ and half-width at most $1.19\,\varepsilon$ for every distribution, whatever the true worst case. As
  for $F_\beta$, no worst-case rule in $n$ exists, because the variance grows like $1/(EZ)$; the rule counts expected positives.
\item \emph{Fast computation} (Algorithm~\ref{alg:ap}). The standard error costs $O(n\log n)$ operations, and is
  consistent (Proposition~\ref{prop:sigma}); it is 250--800 times faster than a bootstrap with $1000$ replications
  (Table~\ref{tab:time}).
\item \emph{Asymptotic theory.} Asymptotic normality of a functional that is not Hadamard differentiable, for the
  untruncated average precision with continuous scores (Theorem~\ref{thm:auprc}, proved through Theorem~\ref{thm:ap-eps} and Proposition~\ref{prop:validate});
  and the worst-case variance bounds (Theorem~\ref{thm:worst}) used as a sample-size factor.
\end{enumerate}

\paragraph{Organization.} Section~\ref{sec:setup} sets out the data, the metric and the tools. Section~\ref{sec:main} states the
main results: asymptotic normality and the confidence interval, the worst-case variance, the planning rule, and the algorithm
for the standard error. Section~\ref{sec:sim} reports simulations at the planned sample sizes and computing times,
Section~\ref{sec:data} analyses the Bank Marketing data, and Section~\ref{sec:disc} discusses limitations and open problems. The
proofs are in the appendices: Appendix~\ref{sec:ap-eps} proves asymptotic normality, by truncation; Appendix~\ref{sec:worst-proofs}
proves the worst-case bounds; and Appendix~\ref{app:Dprime} gives a self-contained proof of the truncated theorem (used as an intermediate device), from the model
on $(S,Z)$; and Appendix~\ref{sec:sigma} proves the consistency of the plug-in standard error.

\section{Setting and definitions}\label{sec:setup}

\begin{definition}[Data and notation]\label{def:data}
The observations $(S_i,Z_i)$, $i=1,\dots,n$, are i.i.d.\ copies of $(S,Z)$, where $S\in\mathbb R$
is a score and $Z\in\{0,1\}$ a label. We write:
\begin{itemize}[nosep]
\item $\pi_1=\pi=P(Z=1)$ and $\pi_0=1-\pi$;
\item $F_1$ and $F_0$ for the cdfs of $S$ given $Z=1$ and $Z=0$; $F=\pi_1F_1+\pi_0F_0$ for the
  marginal cdf; $Q_1(p)=F_1^{-1}(p)=\inf\{t:F_1(t)\ge p\}$;
\item $\eta(s)=P(Z=1\mid S=s)$;
\item $P$ for expectation and $P_n$ for the empirical mean, so that $P_nf=n^{-1}\sum_if(S_i,Z_i)$.
\end{itemize}
\end{definition}

\begin{definition}[Assumptions]\label{def:assumptions}
\begin{enumerate}[label=\textbf{(A\arabic*)},leftmargin=3.2em]
\item\label{A1} \emph{Sampling.} The pairs $(S_i,Z_i)$ are i.i.d., and $0<\pi<1$.
\item\label{A2} \emph{No ties.} The marginal cdf $F$ of the score is continuous.
\end{enumerate}
\end{definition}

\begin{remark}[Consequences of the assumptions]\label{rem:assumptions}
\begin{enumerate}[label=(\roman*),nosep]
\item Under \ref{A1}, \ref{A2} implies that $F_1$ and $F_0$ are continuous too, since an atom of
  either would be an atom of $F=\pi_1F_1+\pi_0F_0$. Hence ties among scores, within or across
  classes, occur with probability zero.
\item Average precision depends on the scores only through their ranks.
  Under \ref{A2}, the map $S\mapsto F(S)$ preserves ranks and makes the score uniform on $(0,1)$.
  So, without loss of generality, $S\sim U(0,1)$ and $P(Z=1\mid S=s)=\eta(s)$ for a measurable
  $\eta:(0,1)\to[0,1]$. Every distribution of this form satisfies \ref{A1}--\ref{A2} whenever
  $0<\int_0^1\eta<1$.
\item No moment or smoothness condition is needed: \ref{A1}--\ref{A2} suffice.
\end{enumerate}
\end{remark}

\begin{definition}[Average precision and its estimator]\label{def:metrics}
With $b(s)=P(S>s)$, $a(s)=P(Z=1,S>s)$ and precision $\rho(s)=a(s)/b(s)=P(Z=1\mid S>s)$, the \emph{average precision}
(AUPRC) is
\[
  M=\mathrm{AP}=E\{\rho(S)\mid Z=1\}=\int\frac{\pi\{1-F_1(s)\}}{1-F(s)}\,dF_1(s).
\]
The precision at recall $\beta$ is $\mathrm{PR}(\beta)=\rho\{Q_1(1-\beta)\}$, so that $\mathrm{AP}=\int_0^1\mathrm{PR}(\beta)\,d\beta$ under \ref{A2}. With
$n_1=\sum Z_i$, the estimator is $\widehat M=\widehat{\mathrm{AP}}=n_1^{-1}\sum_{i:Z_i=1}\widehat\rho(S_i)$, where
$\widehat\rho(s)=P_n\{Z\1(S\ge s)\}/P_n\{\1(S\ge s)\}$. The estimator $\widehat\rho$ counts $S\ge s$, so that each
positive counts itself, as in common software; it is the plug-in of the left-limit form
$\int\pi\{1-F_1(s-)\}/\{1-F(s-)\}\,dF_1(s)$ of the introduction.
On the event $\{n_1=0\}$, which has probability $(1-\pi)^n\to0$, define $\widehat{\mathrm{AP}}$ (and the standard error) arbitrarily;
since an event of vanishing probability changes no limit in probability or in distribution, no asymptotic result below
depends on this choice, and proofs may assume $n_1>0$.
\end{definition}

\begin{remark}[Why the definition counts $S>s$]\label{rem:def}
Under \ref{A2}, $F$ and $F_1$ are continuous, so $F(s-)=F(s)$ and $F_1(s-)=F_1(s)$, and the two forms of $\mathrm{AP}$, with $S>s$
and with $S\ge s$, are the same number. We define $\mathrm{AP}$ with $S>s$ because it is easier to analyze: the upper tails
$P(Z=1,S>s)$ and $P(S>s)$ are right-continuous in $s$, so the precision $\rho$ is cadlag (right-continuous with left limits).
That is the form the integration (Wilcoxon) map of the delta method requires of its integrand (Appendix~\ref{app:Dprime},
Lemma~\ref{lem:blocks}(ii)); the form with $S\ge s$ is left-continuous instead. The estimator keeps the software's convention
$S\ge s$; the proofs make comparison only for the intermediate device of the truncated average precision, where the
difference is $O_p(1/n)$ (Lemma~\ref{lem:plugin}).
\end{remark}

\begin{definition}[Influence function]\label{def:if}
Let the data be i.i.d.\ copies of a random vector $X$; here $X=(S,Z)$. An estimator $\widehat M$ of
$M\in\mathbb R$ is \emph{asymptotically linear with influence function} $\psi$ if
$E\psi(X)=0$, $E\psi(X)^2<\infty$, and
\[
  \widehat M-M=(P_n-P)\psi+o_p(n^{-1/2}),
\]
where $P_n\psi=n^{-1}\sum_i\psi(X_i)$. Then, by the central limit theorem and Slutsky's lemma,
$\sqrt n(\widehat M-M)\to N(0,\sigma^2)$ with $\sigma^2=E\psi^2$, the \emph{asymptotic variance} of $\widehat M$.
\end{definition}

\begin{definition}[Sample-size factors]\label{def:psi}
Let $\mathcal P(\pi)$ be the class of distributions of $(S,Z)$ that satisfy
\ref{A1}--\ref{A2} with $P(Z=1)=\pi$, and let $\mathcal P=\bigcup_{0<\pi<1}\mathcal P(\pi)$. For a
class $\mathcal P'$, let
\[
  \Psi(\mathcal P')=\sup_{\mathcal P'}\sigma^2,\qquad \Psi_1(\mathcal P')=\sup_{\mathcal P'}\pi\,\sigma^2 .
\]
An asymptotic confidence interval $\widehat M\pm z_{\alpha/2}\sigma/\sqrt n$ has half-width at most
$\varepsilon$ for every distribution in $\mathcal P'$ if $n\ge z_{\alpha/2}^2\Psi/\varepsilon^2$, or,
equivalently in terms of the expected number of positives, if
$nEZ\ge z_{\alpha/2}^2\Psi_1/\varepsilon^2$. We use $\Psi_1$ when $\Psi=\infty$ because
$\sigma^2$ grows like $1/\pi$, as for $F_\beta$ in Jiang and Yuan (2026).
\end{definition}

\section{Main results}\label{sec:main}

\subsection{Asymptotic normality and the confidence interval}\label{sec:auprc}

\begin{theorem}[Asymptotic normality]\label{thm:auprc}
Assume \ref{A1}--\ref{A2}. Then
\[
  \sqrt n(\widehat{\mathrm{AP}}-\mathrm{AP})\rightsquigarrow N(0,\sigma^2),\qquad \sigma^2=E\psi(S,Z)^2<\infty .
\]
More precisely, $\widehat M=\widehat{\mathrm{AP}}$ is asymptotically linear (Definition~\ref{def:if}), with influence function
\[
  \psi(s,z)=\frac1\pi\bigl\{z(\rho(s)-M)+h(s,z)\bigr\},\qquad
  h(s,z)=E\Bigl\{Z'\1(S'<s)\frac{z-\rho(S')}{b(S')}\Bigr\},
\]
where $(S',Z')$ is an independent copy of $(S,Z)$.
\end{theorem}

The proof is in Appendix~\ref{sec:ap-eps} (Theorem~\ref{thm:auprc2}). The functional
$\mathrm{AP}=\int\pi\{1-F_1(s)\}/\{1-F(s)\}\,dF_1(s)$ of Definition~\ref{def:metrics} is not Hadamard differentiable in the
sup norm, because of the factor $1/\{1-F(s)\}$ at the top scores. We therefore truncate at a small recall
level, apply the functional delta method to the truncated functional, and let the truncation level
tend to $0$. For continuous scores, confidence intervals for average precision
have so far been studied mainly by simulation or with the bootstrap (Boyd, Eng and Page 2013, Yuan et al.\ 2018). Clémençon and Vayatis (2009) give the limit
of the empirical precision--recall curve uniformly over recall in $[c,1-c]$ only, and
they do not consider its integral. Average precision integrates over all recall levels,
including recall near $0$, i.e.\ the top scores. There precision is estimated based on little data
and large sample theory may not be directly applicable. This is why we truncate and pass to the limit.

\begin{corollary}[Confidence interval]\label{cor:ci}
Assume \ref{A1}--\ref{A2} and $\sigma>0$, and let $\widehat\sigma$ be any estimator with $\widehat\sigma\to\sigma$ in probability, for example the plug-in
estimator of Algorithm~\ref{alg:ap} (Proposition~\ref{prop:sigma}). Then, for $z_{\alpha/2}=\Phi^{-1}(1-\alpha/2)$,
\[
  P\bigl(\mathrm{AP}\in\widehat{\mathrm{AP}}\pm z_{\alpha/2}\widehat\sigma/\sqrt n\bigr)\to1-\alpha\qquad(n\to\infty).
\]
Furthermore, if $\pi\sigma^2<C$, then a simple conservative interval is available via
\[
  \liminf_{n\to\infty}P\bigl[\mathrm{AP}\in\widehat{\mathrm{AP}}\pm z_{\alpha/2}\sqrt{C/n_1}\,\bigr]\ge1-\alpha,
\]
where $n_1$ is the number of positive cases with $Z=1$. (Later we conjecture in Conjecture~\ref{conj:ap} that we can take $C=0.4$.)
\end{corollary}

\begin{proof}
By Theorem~\ref{thm:auprc}, $\sqrt n(\widehat{\mathrm{AP}}-\mathrm{AP})/\sigma\rightsquigarrow N(0,1)$, and $\widehat\sigma/\sigma\to1$ in probability; apply Slutsky's lemma.
For the conservative interval, we may assume $n_1>0$ (Definition~\ref{def:metrics}). Then
$\sqrt n\,z_{\alpha/2}\sqrt{C/n_1}=z_{\alpha/2}\sqrt{C/\widehat\pi}\to z_{\alpha/2}\sqrt{C/\pi}$ in probability. By Slutsky's lemma the coverage
tends to $2\Phi\bigl(z_{\alpha/2}\sqrt{C/(\pi\sigma^2)}\bigr)-1$, which exceeds $1-\alpha$ because $C/(\pi\sigma^2)>1$.
\end{proof}

The condition $\sigma>0$ excludes degenerate cases such as perfect separation, all positives scored above all negatives,
where $\widehat{\mathrm{AP}}=1$ in every sample.

\subsection{Worst-case variance}\label{sec:worst}

For a distribution $P$ of $(S,Z)$ in $\mathcal P$, write $\psi_P$ for the influence function of Theorem~\ref{thm:auprc} and
$\sigma_P^2=\Var_P\psi_P(S,Z)=E_P\psi_P(S,Z)^2$ for the asymptotic variance of $\widehat{\mathrm{AP}}$ under $P$, and $M=\mathrm{AP}$. The proofs are in
Appendix~\ref{sec:worst-proofs}.

\begin{theorem}[Worst-case variance]\label{thm:worst}
Assume \ref{A1}--\ref{A2}.
\begin{enumerate}[label=(\roman*)]
\item \emph{Upper bound.} For every $P\in\mathcal P$,
  \[
    P(Z=1)\,\sigma_P^2\le\begin{cases}\tfrac32M-M^2, & M\ge\tfrac14,\\ 2M-3M^2, & M<\tfrac14,\end{cases}
    \qquad\text{and so}\qquad P(Z=1)\,\sigma_P^2\le\tfrac9{16}.
  \]
\item \emph{Lower bound.} For $\kappa>0$ and $\alpha\in(0,1]$, let $\ell=\log(1+\alpha/\kappa)$, $M^\circ=\alpha-\kappa\ell$, and
  \[
    f(\kappa,\alpha)=\alpha\Bigl(\frac{\alpha}{\kappa+\alpha}-M^\circ\Bigr)^2+(1-\alpha)(M^\circ)^2
    +\kappa\Bigl(\ell-\frac{\alpha}{\kappa+\alpha}\Bigr)^2 .
  \]
  For each $(\kappa,\alpha)$ there are distributions $P_\pi\in\mathcal P(\pi)$ with $\pi\,\sigma^2_{P_\pi}\to f(\kappa,\alpha)$ as $\pi\to0$. Hence
  \[
    \sup_{P\in\mathcal P}P(Z=1)\,\sigma_P^2\ge\sup_{\kappa,\alpha}f(\kappa,\alpha)=0.35374\ldots,
  \]
  attained at $\kappa\approx0.0335$ and $\alpha\approx0.630$. For $\alpha=1$, $f(\kappa,1)=\kappa(1+\kappa)\{\log(1+1/\kappa)-1/(1+\kappa)\}^2$,
  whose maximum is $0.24396\ldots$, at $\kappa\approx0.0943$.
\item \emph{Hence}
  \[
    0.35374\le\sup_{P\in\mathcal P}P(Z=1)\,\Var_P\psi_P(S,Z)\le\tfrac9{16},
  \]
  while
  \[
    \liminf_{\pi\to0}\ \pi\sup_{P\in\mathcal P(\pi)}\sigma_P^2\ge0.35374,\qquad\text{so that}\qquad\sup_{P\in\mathcal P}\sigma_P^2=\infty .
  \]
  In the notation of
  Definition~\ref{def:psi}, $0.35374\le\Psi_1(\mathcal P)\le9/16$ and $\Psi(\mathcal P)=\infty$.
\end{enumerate}
\end{theorem}

The upper bound is loose, because its proof bounds two running means separately (Appendix~\ref{sec:worst-proofs}).
Numerical searches over block configurations, not reported here, found no value of $P(Z=1)\,\sigma_P^2$ above $0.4$.

\begin{conjecture}\label{conj:ap}
$\sup_{P\in\mathcal P}P(Z=1)\,\Var_P\psi_P(S,Z)<0.40$, so that, with Theorem~\ref{thm:worst}(ii), the supremum is $0.4$ to one decimal.
\end{conjecture}

\begin{remark}
This is the same phenomenon as for $F_\beta$ in Jiang and Yuan (2026). A metric that is computed
from the positives and the cases flagged near them has variance of order $1/(n\pi)$. So a rule in
$n$ alone must fail when positives are rare, and a rule in $nEZ$ holds uniformly in $\pi$.
\end{remark}

\subsection{The planning rule}\label{sec:control}

\emph{The problem.} Before the test set is collected, choose its size $n$ so that the $1-\alpha$ confidence interval
$\widehat{\mathrm{AP}}\pm z_{\alpha/2}\widehat\sigma/\sqrt n$ of Corollary~\ref{cor:ci} has half-width, or radius, at most a target $\varepsilon$, for example
$\varepsilon=0.01$. The radius is about $z_{\alpha/2}\sigma/\sqrt n$, where $\sigma^2=\sigma_P^2=\Var_P\psi_P(S,Z)$ is the asymptotic variance of
Theorem~\ref{thm:auprc}. But $\sigma$ depends on the unknown distribution $P$ of $(S,Z)$, so we plan for the worst case over $\mathcal P$, by
Theorem~\ref{thm:worst}. Since $\sigma^2$ grows like $1/\pi$, the rule is stated in the expected number of positives $nEZ=n\pi$.

\begin{corollary}[Planning rule for average precision]\label{cor:ap-planning}
Fix $\alpha$ and a distribution $P\in\mathcal P$ with prevalence $\pi=P(Z=1)$ and
asymptotic variance $\sigma^2=\sigma_P^2>0$ (Theorem~\ref{thm:auprc}), and write $z=z_{\alpha/2}$. For $c>0$ and a target radius $\varepsilon>0$ let
$n_\varepsilon=\lceil cz^2/(\pi\varepsilon^2)\rceil$, so that $n_\varepsilon EZ\ge cz^2/\varepsilon^2$, and let $I_\varepsilon=\widehat{\mathrm{AP}}\pm z\sigma/\sqrt{n_\varepsilon}$, computed from a sample of
size $n_\varepsilon$. Then:
\begin{enumerate}[label=(\roman*),nosep]
\item $P(\mathrm{AP}\in I_\varepsilon)\to1-\alpha$ as $\varepsilon\to0$;
\item for every $\varepsilon$, the half-width $z\sigma/\sqrt{n_\varepsilon}\le\sqrt{\pi\sigma^2/c}\,\varepsilon\le\sqrt{9/(16c)}\,\varepsilon$. For $c=0.4$ this is at most $1.186\,\varepsilon$,
  and below $\varepsilon$ if the conjecture holds;
\item for $c<0.3537$, some distribution in $\mathcal P$ has half-width greater than $\varepsilon$ for all small $\varepsilon$.
\end{enumerate}
The same holds for the interval $\widehat{\mathrm{AP}}\pm z\widehat\sigma/\sqrt{n_\varepsilon}$ with any consistent estimator $\widehat\sigma$ of $\sigma$, such as that of
Algorithm~\ref{alg:ap} (Proposition~\ref{prop:sigma}), with (ii) and (iii) holding for the ratio of the half-width to $\varepsilon$ in the limit, in
probability.
\end{corollary}

\begin{proof}
(i) $n_\varepsilon\to\infty$ as $\varepsilon\to0$, so $\sqrt{n_\varepsilon}(\widehat{\mathrm{AP}}-\mathrm{AP})/\sigma\rightsquigarrow N(0,1)$ by Theorem~\ref{thm:auprc}. (ii) Since $n_\varepsilon\ge cz^2/(\pi\varepsilon^2)$,
$z\sigma/\sqrt{n_\varepsilon}\le\sigma\sqrt{\pi/c}\,\varepsilon$; then use $\pi\sigma^2\le9/16$ (Theorem~\ref{thm:worst}(i)), and $\sqrt{(9/16)/0.4}=1.186$; under the conjecture, $\pi\sigma^2<0.4=c$. (iii) By
Theorem~\ref{thm:worst}(ii), $\Psi_1(\mathcal P)\ge0.35374>c$, so some distribution in $\mathcal P$ has $\pi\sigma^2>c$; and $n_\varepsilon\pi\varepsilon^2/(cz^2)\to1$, so its
half-width divided by $\varepsilon$ tends to $\sqrt{\pi\sigma^2/c}>1$. With $\widehat\sigma$: by Slutsky's lemma for (i), and $\widehat\sigma/\sigma\to1$ in probability
for (ii)--(iii).
\end{proof}

\emph{The recommended rule.} Take $c=0.4$: plan with
\[
  \boxed{\;nEZ\ \ge\ 0.4\,\Bigl(\frac{z_{\alpha/2}}{\varepsilon}\Bigr)^2,\qquad z_{\alpha/2}=\Phi^{-1}(1-\alpha/2)\;}
\]
expected positives. By the corollary, for every distribution in $\mathcal P$, whether or not the conjecture holds, the half-width
is at most $\sqrt{(9/16)/0.4}\,\varepsilon=\tfrac{3\sqrt{10}}{8}\,\varepsilon<1.19\,\varepsilon$; if the conjecture holds, less than
$\varepsilon$. For $z_{\alpha/2}=1.96$ and $\varepsilon=0.01$ the rule asks for $nEZ=15{,}367$. For comparison,
$nEZ\ge21{,}609$ suffices by Theorem~\ref{thm:worst}(i) ($c=9/16$), the rule itself suffices if the conjecture holds,
and at least $13{,}590$ can be needed (Theorem~\ref{thm:worst}(ii)).

\begin{remark}[What the conjecture affects]
The planning rule affects the width of the interval, not its coverage. The plug-in interval
$\widehat M\pm z_{\alpha/2}\widehat{\mathrm{SE}}$ uses a standard error estimated from the data, so its
coverage is asymptotically $1-\alpha$ for every distribution in $\mathcal P$ with $\sigma>0$, whatever rule fixed $n$
(Corollary~\ref{cor:ap-planning}(i) and Proposition~\ref{prop:sigma}).
If the conjecture were false, the recommended rule would give an interval less than $19\%$ wider than
the target: for example, at most $\pm0.0119$ instead of $\pm0.01$. Only an interval of fixed half-width such as $\pm\varepsilon=\pm1.96\sqrt{0.4/(\#\,\text{positive cases})}$, which does not estimate the
asymptotic variance $\sigma^2$, would lose coverage. In the worst case allowed by Theorem~\ref{thm:worst}(i), its asymptotic coverage would
be $2\Phi(1.96/1.186)-1=90\%$ instead of $95\%$.
\end{remark}

\subsection{Computation}\label{sec:time}

The influence function of average precision can be evaluated in $O(n\log n)$ operations: one sort,
followed by cumulative sums. A bootstrap with $B$ replications re-sorts the data $B$ times and
costs $O(Bn\log n)$, so the analytic standard error is faster by a factor of order $B$.

Evaluated term by term, the influence function of average precision would cost $O(n^2)$, and its
variance $O(n^3)$. But the inner average in $h$ runs over the observations scored below a given point.
After sorting, it is a cumulative sum.

\begin{algorithm}[ht]
\caption{Average precision and its influence-function standard error}\label{alg:ap}
\begin{algorithmic}[1]
\Require scores $S_1,\dots,S_n$, labels $Z_1,\dots,Z_n\in\{0,1\}$, $n_1=\sum Z_i$
\State sort the observations by decreasing score; index them $k=1,\dots,n$ from the top
\State $\widehat b_k\gets k_1/n$, \quad $\widehat\rho_k\gets(Z_1+\dots+Z_{k_1})/k_1$, with $k_1$ the last index of $k$'s block of tied scores \Comment{one cumulative sum}
\State $\widehat\pi\gets n_1/n$, \quad $\widehat{\mathrm{AP}}\gets n_1^{-1}\sum_{k:Z_k=1}\widehat\rho_k$
\State $u_k\gets Z_k/\widehat b_k$, \quad $v_k\gets Z_k\widehat\rho_k/\widehat b_k$
\State $T_1(k)\gets\sum_{j\ge k_0}u_j$, \quad $T_2(k)\gets\sum_{j\ge k_0}v_j$, with $k_0$ the first index of $k$'s block of tied scores \Comment{reverse cumulative sums}
\State $\widehat h_k\gets\{Z_kT_1(k)-T_2(k)\}/n$
\State $\widehat\psi_k\gets\{Z_k(\widehat\rho_k-\widehat{\mathrm{AP}})+\widehat h_k\}/\widehat\pi$
\State \Return $\widehat{\mathrm{AP}}$ and $\mathrm{SE}=\mathrm{sd}(\widehat\psi_1,\dots,\widehat\psi_n)/\sqrt n$
\end{algorithmic}
\end{algorithm}

Algorithm~\ref{alg:ap} is the plug-in version of Theorem~\ref{thm:auprc}. In step~6, observation $k$
enters the above-threshold set of every positive $j$ scored at or below it, and changes that
positive's precision by about $(Z_k-\widehat\rho_j)/(n\widehat b_j)$. The sums $T_1$ and $T_2$ add these effects
up in one pass.

\emph{Ties.} Tied scores share the same counts, those at the end of their block, matching the convention $S\ge s$ in $\widehat\rho$; this is also how \texttt{average\_precision\_score} of scikit-learn computes it (see the Introduction).

The standard error $\mathrm{sd}(\widehat\psi_1,\dots,\widehat\psi_n)/\sqrt n$ is consistent (Proposition~\ref{prop:sigma}), and its computing time is in
Section~\ref{sec:timing}.

\section{Simulations}\label{sec:sim}

\emph{Variance formula.} With $S\sim U(0,1)$, $\eta(s)=0.1+0.7s^2$ ($\pi\approx0.333$, $\mathrm{AP}=0.6122$),
$4000$ samples of $n=2000$ give $n\Var(\widehat{\mathrm{AP}})=0.8590$ by Monte Carlo, against $0.8876$ from
Theorem~\ref{thm:auprc}; the Monte Carlo relative standard error is about $2.2\%$. Rerunning with $n=10^4$
and $8000$ samples gives ratios $1.011$ and $1.014$ (standard error $0.016$) for this model and for $\eta(s)=0.3s^3$.
Two near-extreme distributions, a block configuration with $\eta\in\{0,1\}$ near the worst case and a steep logistic $\eta$,
give ratios between $0.962$ and $1.041$ at $n=2000$ and $10^4$ (standard error $0.026$).

\subsection{Coverage at the planned sample sizes}\label{sec:coverage}

We check the planning rule and the plug-in interval together. For each target half-width
$\varepsilon\in\{0.05,0.02\}$ and model, the sample size is the one that Corollary~\ref{cor:ap-planning}, with the
recommended constant $0.4$, prescribes for a $95\%$ Wald interval $\widehat M\pm1.96\,\widehat{\mathrm{SE}}$. The proved
constant $9/16$ gives samples $41\%$ larger. The score is $S\sim U(0,1)$, with:
\begin{itemize}[nosep]
\item \emph{smooth}: $\eta(s)=0.1+0.7s^2$, $\pi=0.33$;
\item \emph{low prevalence}: $\eta(s)=0.3s^3$, $\pi=0.075$;
\item \emph{hard}: a pure-block configuration with $16$ blocks, found by numerical search for a large
  $\pi\sigma^2$, at $\pi=0.05$ (listed in \texttt{coverage/coverage\_lib.R}).
\end{itemize}
Standard errors are from Algorithm~\ref{alg:ap}, which is consistent (Proposition~\ref{prop:sigma}). Each setting has $5000$ replications, so the standard
error of a coverage is about $0.3\%$ (\texttt{coverage/run\_coverage.R}).

\begin{table}[ht]\centering\small
\caption{Coverage (\%) and mean half-width of nominal $95\%$ plug-in intervals for average precision at
the planned sample size $n$; $5000$ replications per setting.}\label{tab:coverage}
\begin{tabular}{lr rrr rrr}\toprule
& & \multicolumn{3}{c}{$\varepsilon=0.05$} & \multicolumn{3}{c}{$\varepsilon=0.02$}\\
\cmidrule(lr){3-5}\cmidrule(lr){6-8}
Model & $M$ & $n$ & cov. & half-w. & $n$ & cov. & half-w.\\\midrule
smooth & 0.612 & 1,844 & 94.3 & 0.042 & 11,525 & 95.3 & 0.017 \\
low prev. & 0.228 & 8,196 & 95.3 & 0.026 & 51,220 & 94.7 & 0.010 \\
hard & 0.544 & 12,293 & 94.6 & 0.048 & 76,826 & 94.7 & 0.019 \\
\bottomrule\end{tabular}
\end{table}

\paragraph{Findings.}
\begin{itemize}
\item \emph{Coverage.} In the six settings coverage lies between $94.3\%$ and $95.3\%$.
\item \emph{The rule is close to sharp in the hard model.} It gives half-widths of $0.048$ and $0.019$,
  just below the targets, because its $\pi\sigma^2$ at $\pi=0.05$ is somewhat below $0.4$.
\item \emph{The rule is conservative for typical models.} In the smooth and low-prevalence models,
  the realized half-widths are well below $\varepsilon$, as a worst-case rule must be. A planner with a pilot
  estimate can instead plug it into the variance formula of Theorem~\ref{thm:auprc}.
\item \emph{Bootstrap.} In the smooth model at $\varepsilon=0.05$, with $1000$ replications and $B=500$,
  nonparametric percentile bootstrap intervals covered $94.6\%$. Their widths were similar to the
  plug-in intervals, which cost about $1/B=1/500$ as much per interval.
\end{itemize}

\subsection{Computing time}\label{sec:timing}

Table~\ref{tab:time} compares Algorithm~\ref{alg:ap} with the nonparametric bootstrap.

\begin{table}[ht]\centering
\caption{Standard error of average precision: Algorithm~\ref{alg:ap} against the nonparametric
bootstrap (R, one core; $\eta(s)=0.1+0.7s^2$, $S\sim U(0,1)$). Bootstrap times are for $B=200$
replications, with $B=1000$ extrapolated linearly.}\label{tab:time}
\begin{tabular}{rcccc}\toprule
$n$ & SE, Alg.~\ref{alg:ap} & time & SE, bootstrap & time ($B=200$ / $1000$)\\\midrule
$10^4$ & 0.0094 & 0.005 s & 0.0093 & 0.3 s / $\approx$1 s\\
$10^5$ & 0.0030 & 0.015 s & 0.0029 & 2.4 s / $\approx$12 s\\
$10^6$ & 0.00094 & 0.16 s & 0.00096 & 24 s / $\approx$2 min\\\bottomrule
\end{tabular}
\end{table}

The two standard errors agree, and Algorithm~\ref{alg:ap} is 250--800 times faster at $B=1000$.

\section{Data example}\label{sec:data}
We use the Bank Marketing data of Moro, Cortez and Rita (2014), from the UCI Machine Learning
Repository (file \texttt{bank-full.csv}). The data record $45{,}211$ clients of a Portuguese bank who
were contacted in a telemarketing campaign, with $11.7\%$ subscribing to a term deposit.

\emph{Score.} A logistic regression fitted on a random half of the clients, with all covariates
except the call duration. The duration is known only after the call, as the data documentation
warns, so it cannot be used for targeting.

\emph{Evaluation.} Average precision is computed on the other half: $n=22{,}606$ clients,
$\widehat\pi=0.118$. The estimate is $0.391$. The plug-in $95\%$ interval (Algorithm~\ref{alg:ap}) is
$[0.370,0.411]$, and the nonparametric percentile bootstrap interval with $B=2000$ is $[0.372,0.411]$;
the ratio of the two standard errors is $1.02$. The plug-in interval costs one sort; the bootstrap
costs $2000$. The computations are in \texttt{data\_example/bank\_example.R}.

\emph{Planning.} Suppose the bank plans a new campaign with a new model and wants average precision to
within $\varepsilon=0.05$. Only the response rate is known in advance, about $12\%$ as in past campaigns; the new
model's scores are not. The recommended rule asks for $n\pi\ge0.4\,(1.96/0.05)^2$, that is, $615$ expected
responders, or $n_{\rm worst}=5{,}122$ clients at $\pi=0.12$ ($7{,}203$ with the proved constant $9/16$). For a model
like the present one this suffices: in random subsamples of $5{,}122$ clients from the validation half, the
half-width ranged from $0.039$ to $0.046$ (mean $0.042$). Had the present data been a pilot, its standard error
would give $(1.96/0.05)^2\,n\,\widehat{\mathrm{SE}}^2=3{,}711$; the worst-case rule asks for about $1.4$ times as much
($1.9$ with $9/16$), but needs only the response rate.

\section{Discussion}\label{sec:disc}
\paragraph{Summary.} Average precision is a functional of the joint distribution of score and label.
It is not Hadamard differentiable, but its formal derivative is the right influence function, and
it gives a plug-in standard error in $O(n\log n)$ operations. As for $F_\beta$ in Jiang and Yuan (2026),
the worst-case variance is unbounded on the scale of $n$ and bounded on the scale of $nEZ$
(Theorem~\ref{thm:worst}(iii)). So the sample-size rule counts positives, not cases.

\paragraph{Practical recommendation.} The factor on the $nEZ$ scale lies in $[0.3537,9/16]$, so
\[
  nEZ\ \ge\ 0.57\,(z_{\alpha/2}/\varepsilon)^2
\]
expected positives always suffice. We recommend the rule
\[
  \boxed{\;nEZ\ \ge\ 0.4\,(z_{\alpha/2}/\varepsilon)^2\;}
\]
It gives half-width at most $1.19\,\varepsilon$ in any case, and less than $\varepsilon$ if
Conjecture~\ref{conj:ap} holds (Corollary~\ref{cor:ap-planning}). The coverage of the plug-in interval does
not depend on the conjecture. In the Bank Marketing data the two rules were within factors $1.4$ and
$1.9$ of a pilot-based estimate.

\paragraph{When to plan with the worst case, and when with a pilot.} The worst-case rule needs only
the prevalence, or a lower bound for it, while a pilot-based size needs the variance for the model at
hand. When a large pilot with the final model is cheap, its plug-in variance gives a smaller $n$, and
the worst-case rule is only an upper bound. The worst-case rule is the natural choice in the
following situations.
\begin{itemize}
\item \emph{Before the model or the test set exists.} The prevalence is often known from outside the
  study, from registries, base rates of fraud or default, or past response rates. The variance
  depends on the joint distribution of the score and the label, and is known only after the model has
  been built and scored. Study protocols and funding applications have to fix $n$ in advance.
\item \emph{When positives are rare.} A pilot then contains few positives, so its variance estimate
  is itself noisy. The worst-case rule protects against an optimistic pilot.
\item \emph{When one test set serves several models.} Benchmarks, model selection and retraining
  evaluate different models on the same test set. A pilot variance belongs to one model; the worst
  case covers all of them.
\end{itemize}

\paragraph{Other metrics.} The approach of this paper applies to other areas under curves: write the
metric as a functional of the joint distribution of score and label, linearize it, and bound the
asymptotic variance over all distributions. For an i.i.d.\ test set the same steps give the following results,
which we state without proof; $M=P(S_1>S_0)$ denotes the ROC AUC and $\pi_0=1-\pi$.
\begin{itemize}
\item \emph{ROC AUC.} Its variance is asymptotically equivalent to the classical two-sample variance (DeLong, DeLong and
  Clarke-Pearson 1988) with $n_1$ and $n_0$ replaced by $n\pi$ and $n\pi_0$. The bound
  $\sigma^2\le M(1-M)/\min(\pi,\pi_0)$ of van Dantzig (1951) then gives the rule
  $n\min(\pi,\pi_0)\ge M(1-M)(z_{\alpha/2}/\varepsilon)^2$, at most $\tfrac14(z_{\alpha/2}/\varepsilon)^2$.
\item \emph{LIFT AUC.} $M_L=P(S_1>S)=\pi/2+\pi_0M$, which ranges over $[\pi/2,\,1-\pi/2]$ and equals $\tfrac12$
  for a random ranking. Its asymptotic variance is $\sigma_L^2=\pi\pi_0(M-\tfrac12)^2+\pi_0^2\sigma^2$, where the
  first term is the price of the random class split. The sharp bound
  $\sigma_L^2\le\pi_0^2/\{4\min(\pi,\pi_0)\}$ gives, for $\pi\le\tfrac12$, the rule
  $n\pi\ge\tfrac14(1-\pi)^2(z_{\alpha/2}/\varepsilon)^2$ expected positives, so the worst-case factor on the
  scale of expected positives is $1/4$.
\item \emph{Normalized LIFT AUC.} $(M_L-\tfrac12)/(\tfrac12-\tfrac12\pi)=2M-1$, the Gini coefficient or accuracy
  ratio (Engelmann, Hayden and Tasche 2003). The identity holds exactly in every sample, so the variance
  is $4\sigma^2\le4M(1-M)/\min(\pi,\pi_0)$.
\end{itemize}
As for average precision, the worst case for the LIFT AUC is unbounded on the scale of $n$ and bounded
on the scale of expected positives; for the ROC AUC and the Gini coefficient the relevant count is that
of the smaller class.

\paragraph{Limitations and open problems.}
\begin{enumerate}
\item \emph{The sharp constant.} The proved range is $[0.3537,9/16]$. A proof of Conjecture~\ref{conj:ap},
  or of the exact value of $\Psi_1$, is open.
\item \emph{A fitted score.} We treat the scoring rule as given. When it is fitted on different data sets,
  the variability of the fitted rule adds a further term, as
  discussed for fixed rules in Jiang and Yuan (2026, Appendix~5.5).
\item \emph{Finite-sample intervals.} Our intervals are asymptotic. For the area under the ROC curve, Cortes and Mohri (2004)
  give non-asymptotic intervals from Chebyshev's inequality. Finite-sample intervals for average precision are open.
\end{enumerate}

\section*{Code and data availability}
The data are the Bank Marketing data of Moro, Cortez and Rita (2014), from the UCI Machine Learning
Repository (CC BY 4.0). The R programs that reproduce every numerical result, table and figure in this paper, and the R
package \texttt{aucplan}, will be made available at figshare, doi:10.6084/m9.figshare.35155729 (MIT License), when
the paper is published in a journal. The archive's file \texttt{replication/README.md} maps each result to its program, running time and expected
output, and \texttt{replication/ENVIRONMENT.md} lists the software versions. Random seeds are fixed in the programs.

\acks{The main idea of this paper is the author's: to extend Jiang and Yuan (2026) to a metric with a varying threshold, using the
functional delta method to derive the asymptotic distribution and confidence intervals; to use a bound on the asymptotic variance to plan the sample size; to plan in terms of the number of
positives; and to simplify computation by analytic influence-function formulas for the standard errors. Writing
AP as a functional of the bivariate cdf for $(S,Z)$ to apply the functional delta method, and the formal derivation of its influence function, are also the author's. Generative AI
(Claude Opus~5.5, Anthropic) was used extensively, under the author's direction, for the rigorous proofs, the worst-case
analysis and other derivations, verifications, the numerical work and software, preparing the figures, and drafting the text;
the author directed and reviewed the content and is responsible for it.

No external funding supported this work. The author declares no competing interests.}

\appendix
\section{Proof of asymptotic normality, by truncation}\label{sec:ap-eps}

\subsection{Two tools}\label{sec:tools}

The proof uses the sub-distribution functions of score and label, and a general step that validates a formal influence
function for a functional that is not Hadamard differentiable.

\begin{definition}[Notation: sub-distribution functions]\label{def:H}
For $j\in\{0,1\}$ let
\[
  H_j(t)=P(Z=j,\,S\le t),\qquad \widehat H_j(t)=P_n\{\1(Z=j)\1(S\le t)\},
\]
and write $H=(H_1,H_0)$ and $\widehat H=(\widehat H_1,\widehat H_0)$. Note that $H_1(\infty)=\pi$, $H_1+H_0=F$ and
$F_j=H_j/H_j(\infty)$. For a pair $h=(h_1,h_0)$ of bounded functions on $\bar{\mathbb R}$ write $h_+=h_1+h_0$, and
$\tau_j(t)=h_j(\infty)-h_j(t)$ for the upper tail of $h_j$; $T_j(t)=H_j(\infty)-H_j(t)$ and $T_+=T_1+T_0$ are the upper tails
of $H$, so that $T_+=b$ and $\rho=T_1/T_+$. For $x=(s,z)$ let $\delta_x=(z\1(s\le\cdot),(1-z)\1(s\le\cdot))$, so that
$\widehat H-H=n^{-1}\sum_i(\delta_{X_i}-H)$. Under \ref{A1}--\ref{A2}, $\sqrt n(\widehat H-H)$ converges weakly to a tight, centred
Gaussian process $\mathbb G_H$, with covariance $\Cov\{\mathbb G_{H,j}(s),\mathbb G_{H,k}(t)\}=\1(j=k)H_j(s\wedge t)-H_j(s)H_k(t)$
(Fact~\ref{fact:A} in Appendix~\ref{app:Dprime}).
\end{definition}

\paragraph{Validating a formal influence function.} Average precision is not Hadamard
differentiable, because of the factor $1/T_+$ at the top scores. Its formal derivative is
nevertheless the right influence function. The following proposition gives a general way to prove
this, by approximating with estimators that are asymptotically linear.

\begin{proposition}[Validating a formal influence function]\label{prop:validate}
Let the data be i.i.d.\ copies of $X$, and let $\widehat M$ and $\widehat M_k$, $k=1,2,\dots$, be estimators of $M$ and $M_k$. Let $\psi$
satisfy $E\psi(X)=0$ and $E\psi(X)^2<\infty$; for example, $\psi$ is the formal derivative. Suppose:
\begin{enumerate}[label=(\alph*),nosep]
\item each $\widehat M_k$ is asymptotically linear (Definition~\ref{def:if}), with influence function $\psi_k$;
\item $E(\psi_k-\psi)^2\to0$ as $k\to\infty$;
\item $\lim_k\limsup_nE|D_{k,n}|=0$, where $D_{k,n}=\sqrt n\{(\widehat M-M)-(\widehat M_k-M_k)\}$.
\end{enumerate}
Then $\widehat M$ is asymptotically linear with influence function $\psi$.
\end{proposition}

\begin{proof}
Write
$\sqrt n(\widehat M-M)-\sqrt nP_n\psi=\{\sqrt n(\widehat M_k-M_k)-\sqrt nP_n\psi_k\}+D_{k,n}-\sqrt nP_n(\psi-\psi_k)$.
For each fixed $k$ the first term tends to $0$ in probability, by (a). The third has
$E|\sqrt nP_n(\psi-\psi_k)|\le\mathrm{sd}(\psi-\psi_k)$, by the Cauchy--Schwarz inequality, because $E(\psi-\psi_k)=0$ ($E\psi_k=0$ is part of (a)). Fix $\nu>0$. If the
left side exceeds $\nu$, then the first term exceeds $\nu/2$ in absolute value, or the sum of the other two does.
Hence, by Markov's inequality applied to the other two,
\[
\begin{aligned}
  P\bigl\{|\sqrt n(\widehat M-M)-\sqrt nP_n\psi|>\nu\bigr\}\le{}&
  P\bigl\{|\sqrt n(\widehat M_k-M_k)-\sqrt nP_n\psi_k|>\nu/2\bigr\}\\
  &+\frac2\nu\Bigl\{E|D_{k,n}|+\mathrm{sd}(\psi-\psi_k)\Bigr\}.
\end{aligned}
\]
The first probability tends to $0$ as $n\to\infty$, for each fixed $k$. So
\[
  \limsup_nP\bigl\{|\sqrt n(\widehat M-M)-\sqrt nP_n\psi|>\nu\bigr\}\le\frac2\nu\Bigl\{\limsup_nE|D_{k,n}|+\mathrm{sd}(\psi-\psi_k)\Bigr\}
\]
for every $k$. The left side does not depend on $k$, and the right side tends to $0$ as $k\to\infty$, by (b) and (c).
\end{proof}

In applications, $\widehat M_k$ is a truncated or smoothed version of $\widehat M$; (b) follows by dominated
convergence; and (c) is the real work. For average precision, $\widehat M_k$ removes the top recall levels,
and (c) is an elementary binomial estimate (Proposition~\ref{prop:tail}).

\subsection{Truncated average precision}\label{sec:trunc}

We truncate average precision at a small recall level $\xi$. The truncation is only an auxiliary
device: the proof lets $\xi\to0$, and $\xi$ is never chosen by the user.

\begin{definition}[Truncated average precision]\label{def:ap-eps}
For $\xi\in(0,1)$, let $q_\xi$ satisfy $F_1(q_\xi)=1-\xi$; the recall at
$q_\xi$ is $\xi$. Put
\[
  \mathrm{AP}_\xi=\int_\xi^1\mathrm{PR}(\beta)\,d\beta=E\{\rho(S)\1(S\le q_\xi)\mid Z=1\},
\]
and estimate it by $\widehat{\mathrm{AP}}_\xi=n_1^{-1}\sum\widehat\rho(S_i)$, the sum running over the
positives other than the $\lfloor\xi n_1\rfloor$ highest-scored ones. Since $\rho\le1$,
\[
  0\le\mathrm{AP}-\mathrm{AP}_\xi\le\xi\qquad\text{and}\qquad
  0\le\widehat{\mathrm{AP}}-\widehat{\mathrm{AP}}_\xi\le\xi+1/n_1 .
\]
\end{definition}

\begin{theorem}[Truncated average precision]\label{thm:ap-eps}
Assume \ref{A1}--\ref{A2}, and that $F_1$ is differentiable at $q_\xi$ with
$f_1(q_\xi)>0$. Then $\widehat{\mathrm{AP}}_\xi$ is asymptotically linear with influence
function
\[
  \psi_\xi(s,z)=\frac1\pi\Bigl[z\bigl\{(\rho(s)-\rho(q_\xi))\1(s\le q_\xi)+\rho(q_\xi)(1-\xi)
  -\mathrm{AP}_\xi\bigr\}+h_\xi(s,z)\Bigr],
\]
where $h_\xi(s,z)=E\{Z'\1(S'<s,\ S'\le q_\xi)(z-\rho(S'))/b(S')\}$ is $h$ of
Theorem~\ref{thm:auprc} restricted to $S'\le q_\xi$. As $\xi\to0$,
$\Var\psi_\xi\to\Var\psi$.
\end{theorem}

\begin{proof}
\emph{The functional.} For a pair $G=(G_1,G_0)$ of nondecreasing cadlag functions on $\bar{\mathbb R}$ with
$G_j(-\infty)\ge0$ and $G_1(\infty)+G_0(\infty)\le1$ (the domain $\mathbb D_\varphi$ of Appendix~\ref{app:Dprime}), let
$\rho_G=\{G_1(\infty)-G_1\}/\{G_+(\infty)-G_+\}$, with $0/0:=0$, $Q_1^G(p)=\inf\{t:G_1(t)/G_1(\infty)\ge p\}$, and
\[
  \varphi_\xi(G)=G_1(\infty)^{-1}\int_{(-\infty,\,Q_1^G(1-\xi)]}\rho_G\,dG_1 .
\]
Then $\rho_H=T_1/T_+=\rho$ (Definition~\ref{def:metrics}), $Q_1^H(1-\xi)=q_\xi$, and $\varphi_\xi(H)=\mathrm{AP}_\xi$.

Note that $H$ is a continuous linear mapping of the cdf of $(S,Z)$ in sup norm. By applying the Donsker result of
Example~2.1.3 of van der Vaart and Wellner (1996) to the empirical cdf of $(S,Z)$, we know that $\sqrt n(\widehat H-H)$
converges to a tight zero-mean Gaussian process limit $\mathbb G_H$. Then the Hadamard derivative $\varphi'_\xi(h)$ of
$\varphi_\xi$ at $H$, tangentially to a set that contains the sample paths of $\mathbb G_H$ almost surely, can be derived from
the chain rule with compositions of maps that are either standard or elementary, including the integration (Wilcoxon)
map, a quantile, and division by a denominator bounded below by a positive constant. When the Hadamard derivative of
the integration (Wilcoxon) map uses integration by parts according to the second part of Lemma~3.9.17 of van der Vaart
and Wellner (1996), the corresponding mapping $\varphi'_\xi(h)$ can be shown to be continuous and linear on a larger space
that contains the cadlag functions with the sup norm. This implies a stronger version of the delta method, similar to
Theorem~20.8 of van der Vaart (1998):
\[
  \sqrt n\{\varphi_\xi(\widehat H)-\varphi_\xi(H)\}=\varphi'_\xi\{\sqrt n(\widehat H-H)\}+o_p(1)
  =\sqrt n\,n^{-1}\sum_{i=1}^n\varphi'_\xi(\delta_{X_i}-H)+o_p(1).
\]

Next we notice that although $\varphi_\xi(H)=\mathrm{AP}_\xi$, $\varphi_\xi(\widehat H)$ and $\widehat{\mathrm{AP}}_\xi$ are defined to average over
slightly different estimators of $\rho_H(s)$, where the point $s$ is excluded in the former case and not in the latter.
This leads to an $O_p(1/n)$ difference when $\rho_H$ is estimated over order-$n$ observations, and this does not change the
limiting behavior, so we have
\[
  \sqrt n\{\widehat{\mathrm{AP}}_\xi-\mathrm{AP}_\xi\}=\sqrt n\{\varphi_\xi(\widehat H)-\varphi_\xi(H)\}+o_p(1)
  =\sqrt n\,n^{-1}\sum_{i=1}^n\varphi'_\xi(\delta_{X_i}-H)+o_p(1).
\]

The derivation of $\varphi'_\xi(\delta_x-H)$ leads to four parts:
\begin{itemize}
\item $h_\xi(s,z)/\pi$,
\item $\{z\rho(s)\1(s\le q_\xi)-\pi\mathrm{AP}_\xi\}/\pi$,
\item $-\rho(q_\xi)z\{\1(s\le q_\xi)-(1-\xi)\}/\pi$,
\item $-\mathrm{AP}_\xi(z-\pi)/\pi$.
\end{itemize}
Collecting terms gives $\psi_\xi$, with $E\psi_\xi=0$.

Appendix~\ref{app:Dprime} gives the details, with every symbol defined from the model: the weak convergence and the
sample paths (Fact~\ref{fact:A}); the chain rule and the derivative \eqref{eq:deriv-old} (Proposition~\ref{prop:hadamard}); its
extension to all cadlag pairs, with $|\varphi'_\xi h|\le C_\xi\|h\|_\infty$ (Section~\ref{sec:steps12}); the delta method in the stronger
form (Lemma~\ref{lem:lin}); the $O_p(1/n)$ difference (Lemma~\ref{lem:plugin}); and the four parts
(Proposition~\ref{prop:psi}).

\emph{Limit $\xi\to0$.} As $\xi\to0$, $\psi_\xi\to\psi$ pointwise. The braces are bounded by $3$, and
$|h_\xi(s,z)|\le\log\{1/b(s)\}$ by the argument of Lemma~\ref{lem:h}(i). So
$|\psi_\xi|\le\{3+\log(1/b(S))\}/\pi$, which is square-integrable because $b(S)\sim U(0,1)$, and
dominated convergence gives $\Var\psi_\xi\to\Var\psi$.
\end{proof}

\begin{corollary}[No density assumption, for almost every $\xi$]\label{cor:ap-eps-ae}
Assume \ref{A1}--\ref{A2}. Then the conclusion of Theorem~\ref{thm:ap-eps} holds for Lebesgue-almost
every $\xi\in(0,1)$.
\end{corollary}

\begin{proof}
The metric and its estimator depend on the scores only through their ranks. By
Remark~\ref{rem:assumptions}(ii) we may therefore take $F$ uniform on $(0,1)$, and Theorem~\ref{thm:ap-eps}
may be applied in these coordinates.
\begin{enumerate}[label=(\alph*),nosep]
\item \emph{$F_1$ is Lipschitz.} Since $\pi\,dF_1\le dF=du$, $F_1$ is Lipschitz with constant $1/\pi$,
  on $[0,1]$ with $F_1(0)=0$ and $F_1(1)=1$. Hence it is absolutely continuous, and so differentiable
  Lebesgue-almost everywhere, with $F_1(u)=\int_0^uF_1'$ and $F_1'=\eta/\pi$ almost everywhere.
\item \emph{The bad set is $\mu_1$-null.} Let $N_1$ be the set where $F_1$ is not differentiable and
  $N_2$ the set where $F_1'=0$, and let $\mu_1$ be the law of $S$ given $Z=1$. Then $\mu_1(N_1)=0$,
  because $\mu_1$ has density at most $1/\pi$ and $N_1$ is Lebesgue-null. Also
  $\mu_1(N_2)=\int_{N_2}F_1'\,du=0$.
\item \emph{Mapping to recall levels.} Since $F_1$ is continuous and nondecreasing, $F_1(I)$ is an
  interval of length $\mu_1(I)$ for every open interval $I$. Given a set $A$ and $\epsilon>0$, cover $A$
  by an open set $U$ with $\mu_1(U)\le\mu_1(A)+\epsilon$; $U$ is a countable union of disjoint open
  intervals, so $\mathrm{Leb}^*\{F_1(A)\}\le\mu_1(A)$. Hence the set of $\xi=1-F_1(q)$ with
  $q\in N_1\cup N_2$ is Lebesgue-null, by (b). It contains every level at which $F_1$ is flat, where
  $q_\xi$ would not be unique, because $F_1'=0$ inside a flat interval.
\end{enumerate}
For every other $\xi$, $F_1$ is differentiable at the unique $q_\xi$ with
$f_1(q_\xi)>0$, which is the assumption of Theorem~\ref{thm:ap-eps}.
\end{proof}

\begin{proposition}[The removed region is negligible]\label{prop:tail}
Assume \ref{A1}--\ref{A2}, let $\xi\in(0,1)$, and let
$D_{\xi,n}=\sqrt n\{(\widehat{\mathrm{AP}}-\mathrm{AP})-(\widehat{\mathrm{AP}}_\xi-\mathrm{AP}_\xi)\}$. Then
\[
  \limsup_{n\to\infty}E|D_{\xi,n}|\le14\sqrt{\xi/\pi}.
\]
\end{proposition}

\begin{proof}
\emph{Notation.} Let $q=q_\xi$, so that $P(S>q\mid Z=1)=\xi$. Let $T$ be the set of the
$k=\lfloor\xi n_1\rfloor$ highest-scored positives in the sample, $T^*$ the set of positives with
$S_i>q$, and $N^*=|T^*|$. Both are sets of top-scored positives, so one contains the other, and
$|T\,\triangle\,T^*|=|k-N^*|$. By definition,
$\widehat{\mathrm{AP}}-\widehat{\mathrm{AP}}_\xi=n_1^{-1}\sum_{i\in T}\widehat\rho(S_i)$ and
$\mathrm{AP}-\mathrm{AP}_\xi=\pi^{-1}E\{Z\rho(S)\1(S>q)\}$.

\emph{Decomposition.} Since $0\le\rho,\widehat\rho\le1$,
\[
  \frac{|D_{\xi,n}|}{\sqrt n}\le\underbrace{\frac1{n_1}\sum_{i\in T^*}|\widehat\rho(S_i)-\rho(S_i)|}_{(a)}
  +\underbrace{\frac{2|k-N^*|}{n_1}}_{(b)}
  +\underbrace{\Bigl|\frac1{n_1}\sum_{i\in T^*}\rho(S_i)-\frac1\pi E\{Z\rho(S)\1(S>q)\}\Bigr|}_{(c)} .
\]
Let $G=\{n_1\ge n\pi/2\}$, and write $E\{X;G\}=E(X\1_G)$ for the expectation of $X$ over the event $G$;
this is not a conditional expectation. Then $E|D_{\xi,n}|=E\{|D_{\xi,n}|;G\}+E\{|D_{\xi,n}|;G^c\}$.
On $G^c$, $|D_{\xi,n}|\le2\sqrt n$, because both differences lie in $[0,1]$.
Hence $E\{|D_{\xi,n}|;G^c\}\le2\sqrt n\,P(G^c)\to0$ by a Chernoff bound. On $G$, $1/n_1\le2/(n\pi)$. So each
term is bounded by $2/(n\pi)$ times a sum over the sample, and $E\{\cdot\,;G\}$ is at most the
unconditional expectation of that sum, to which the i.i.d.\ calculations below apply.

\emph{Term (a): the estimation error of $\widehat\rho$, including the point itself.} Fix a positive
$i$ with score $s$. Let $B'$ be the number of other observations with $S\ge s$, and $A'$ the number
of positives among them. Then $\widehat\rho(s)=(A'+1)/(B'+1)$ exactly; this is the leave-one-out
representation. The other observations are independent of $(S_i,Z_i)$, so $B'\sim\mathrm{Bin}(n-1,P(S\ge s))$, and
$P(S\ge s)=b(s)$ by \ref{A2}. Given $B'$, the labels of those $B'$ observations are i.i.d.\ Bernoulli with success
probability $P(Z=1\mid S\ge s)$, which is $\rho(s)$ by \ref{A2}, so $A'\mid B'\sim\mathrm{Bin}(B',\rho(s))$. Hence
\[
  |\widehat\rho(s)-\rho(s)|\le\frac{|A'-\rho B'|+1}{B'+1},\qquad
  E\{|A'-\rho B'|\mid B'\}\le\tfrac12\sqrt{B'} .
\]
For $B\sim\mathrm{Bin}(m,b)$, the identity $\binom mk/(k+1)=\binom{m+1}{k+1}/(m+1)$ gives
$E\{1/(B+1)\}=\{1-(1-b)^{m+1}\}/\{(m+1)b\}$, so $E\{1/(B'+1)\}\le1/(nb(s))$. With Jensen's inequality for
the concave square root, $E\{(B'+1)^{-1/2}\}\le(nb(s))^{-1/2}$. Conditioning on $B'$ first, and using
$\sqrt{B'}\le\sqrt{B'+1}$,
\[
\begin{aligned}
  E\{|\widehat\rho(s)-\rho(s)|\mid S_i=s,\,Z_i=1\}
  &\le E\Bigl\{\frac{E(|A'-\rho B'|\mid B')+1}{B'+1}\Bigr\}\\
  &\le E\Bigl\{\tfrac12(B'+1)^{-1/2}+(B'+1)^{-1}\Bigr\}\\
  &\le\tfrac12(nb(s))^{-1/2}+(nb(s))^{-1}\le\tfrac32(nb(s))^{-1/2}.
\end{aligned}
\]
The last step holds trivially when $nb(s)<1$, because the left side is at most $1$. Since
$(a)\1_G\le\frac2{n\pi}\sum_{i=1}^nZ_i\1(S_i>q)|\widehat\rho(S_i)-\rho(S_i)|$, and the summands are
identically distributed (they are not independent, since $\widehat\rho$ uses the whole sample),
conditioning on $(S_1,Z_1)$ gives
\[
  \sqrt n\,E\{(a);G\}\le\frac{2}{\pi\sqrt n}\,n\,E\Bigl\{Z\1(S>q)\frac{3/2}{\sqrt{nb(S)}}\Bigr\}
  =\frac3\pi E\{Z\1(S>q)\,b(S)^{-1/2}\}.
\]
To bound the last expectation, use the tail coordinate $U=b(S)$, which is uniform on $(0,1)$, and write
$\eta(u)=P(Z=1\mid U=u)$ (Definition~\ref{def:u} below). The event $S>q$ is $U<u_q$, with $u_q=b(q)$, so
the expectation is $\int_0^{u_q}\eta(u)u^{-1/2}du$, where $0\le\eta\le1$ and
$\int_0^{u_q}\eta=P(Z=1,S>q)=\pi\xi$. Since $u^{-1/2}$ is decreasing, the integral is largest when all the
mass of $\eta$ is at the left end: with $c=\pi\xi\le u_q$ and $\eta^*=\1_{[0,c]}$,
\[
  \int_0^{u_q}(\eta^*-\eta)u^{-1/2}du=\int_0^c(1-\eta)u^{-1/2}du-\int_c^{u_q}\eta\,u^{-1/2}du
  \ge c^{-1/2}\Bigl\{\int_0^c(1-\eta)-\int_c^{u_q}\eta\Bigr\}=0 .
\]
Hence the expectation is at most $\int_0^{\pi\xi}u^{-1/2}du=2\sqrt{\pi\xi}$, and
$\sqrt n\,E\{(a);G\}\le6\sqrt{\xi/\pi}$.

\emph{Term (b): the random truncation point.} We have
$|k-N^*|\le1+|\xi n_1-N^*|$, and $\xi n_1-N^*=\sum_jZ_j\{\xi-\1(S_j>q)\}$ is a sum of i.i.d.\
mean-zero terms with variance $\pi\xi(1-\xi)$. Hence $E|k-N^*|\le1+\sqrt{n\pi\xi}$. Since
$(b)\1_G\le4|k-N^*|/(n\pi)$,
$\sqrt n\,E\{(b);G\}\le\frac{4}{\pi\sqrt n}E|k-N^*|\le\frac{4}{\pi\sqrt n}(1+\sqrt{n\pi\xi})\to4\sqrt{\xi/\pi}$.

\emph{Term (c): a centred average.} Write $f=Z\rho(S)\1(S>q)$, so that $Ef^2\le\pi\xi$. Then
\[
  (c)=\Bigl|\frac n{n_1}(P_n-P)f+\Bigl(\frac n{n_1}-\frac1\pi\Bigr)Pf\Bigr|.
\]
On $G$, $n/n_1\le2/\pi$ and, with $\widehat\pi=n_1/n\ge\pi/2$,
$|n/n_1-1/\pi|=|\pi-\widehat\pi|/(\pi\widehat\pi)\le2|\widehat\pi-\pi|/\pi^2$. Hence
\[
  (c)\1_G\le\frac2\pi|(P_n-P)f|+\frac{2Pf}{\pi^2}|\widehat\pi-\pi| .
\]
Here $\sqrt nE|(P_n-P)f|\le(Ef^2)^{1/2}\le\sqrt{\pi\xi}$, $\sqrt nE|\widehat\pi-\pi|\le\sqrt{\pi(1-\pi)}$ and $Pf\le\pi\xi$.
So the first part contributes at most $(2/\pi)\sqrt{\pi\xi}=2\sqrt{\xi/\pi}$ to $\sqrt nE\{(c);G\}$, and the
second at most $2\xi\sqrt{(1-\pi)/\pi}\le2\sqrt{\xi/\pi}$.

Adding the bounds for the terms on $G$, $6+4+2+2=14$; the part on $G^c$ tends to $0$.
\end{proof}

\begin{theorem}[Average precision]\label{thm:auprc2}
Assume \ref{A1}--\ref{A2}. Then $\widehat{\mathrm{AP}}$ is asymptotically linear with influence function
$\psi$ of Theorem~\ref{thm:auprc}. This proves Theorem~\ref{thm:auprc}.
\end{theorem}

\begin{proof}
By Lemma~\ref{lem:h}(i), $E\psi=0$ and $E\psi^2<\infty$. Apply Proposition~\ref{prop:validate}, with
$\widehat M=\widehat{\mathrm{AP}}$, $M=\mathrm{AP}$, $\widehat M_k=\widehat{\mathrm{AP}}_{\xi_k}$ and $M_k=\mathrm{AP}_{\xi_k}$ for a sequence $\xi_k\to0$ in the full-measure set of
Corollary~\ref{cor:ap-eps-ae}.
\begin{itemize}[nosep]
\item (a) holds by Theorem~\ref{thm:ap-eps}, with $\psi_k=\psi_{\xi_k}$.
\item (b) holds because, as the proof of Theorem~\ref{thm:ap-eps} shows, $\psi_\xi\to\psi$ pointwise with
  a square-integrable dominating function.
\item (c) holds because $D_{k,n}=D_{\xi_k,n}$ and $\limsup_nE|D_{\xi,n}|\le14\sqrt{\xi/\pi}$, by Proposition~\ref{prop:tail}.\qedhere
\end{itemize}
\end{proof}

\begin{definition}[Tail coordinate]\label{def:u}
Let $u=b(s)=P(S>s)$. Under $F$, $U=b(S)\sim U(0,1)$, and small $u$ corresponds to high scores.
Write $\eta(u)$ for $P(Z=1\mid U=u)$ and, with the same abuse of notation, $a(u)$ for the mass of
positives above $s$: $a(u)=P(Z=1,\,U\le u)=\int_0^u\eta(v)\,dv$, which equals $a(s)$. The precision is then
$\rho(u)=a(u)/u$, which is locally Lipschitz on $(0,1]$, with $\rho(1)=\pi$ and
$\rho'(u)=\{\eta(u)-\rho(u)\}/u$ almost everywhere.
\end{definition}

\begin{proposition}[The influence function in the tail coordinate]\label{prop:if-u}
Assume \ref{A1}--\ref{A2}. For a point at tail level $u$,
\[
  \pi\psi(u,1)=\pi-M+\int_u^1\frac{\rho(v)\{1-\eta(v)\}}{v}\,dv,\qquad
  \pi\psi(u,0)=-\int_u^1\frac{\rho(v)\eta(v)}{v}\,dv .
\]
In particular, $\psi$ is constant on every interval of scores containing only positives, or only
negatives, and $\psi=0$ for negatives scored below all positives.
\end{proposition}

\begin{proof}
In the tail coordinate, $S'<s$ means $U'>u$, so
$h(u,z)=\int_u^1(z-\rho(v))\eta(v)v^{-1}dv$. For $z=0$ this is the second formula. For $z=1$,
\[
  \pi\psi(u,1)-\Bigl\{\pi-M+\int_u^1\frac{\rho(1-\eta)}{v}\Bigr\}
  =\rho(u)-\pi+\int_u^1\frac{\eta-\rho}{v}\,dv=\rho(u)-\pi+\int_u^1\rho'(v)\,dv=0 .
\]
On an interval containing only positives, $\eta=1$, so the integrand of the first formula vanishes
there and $\psi(\cdot,1)$ is constant. Similarly, $\eta=0$ on an interval containing only negatives,
and $\psi(\cdot,0)$ is constant. Below all positives, $\eta=0$ on $(u,1]$, so $\psi(u,0)=0$.
\end{proof}

\begin{lemma}\label{lem:h}
Assume \ref{A1}--\ref{A2}.
\begin{enumerate}[label=(\roman*)]
\item $|h(s,z)|\le\log\{1/b(s)\}$, hence $Eh^2\le2$, and $E\psi=0$.
\item $Eh^2=2E\bigl[Z'Z''\1(S'<S'')\rho(S'')\{1-\rho(S'')\}/b(S')\bigr]$, where $(S',Z')$ and
  $(S'',Z'')$ are independent copies of $(S,Z)$.
\end{enumerate}
\end{lemma}

\begin{proof}
(i) Since $|z-\rho|\le1$ and $\eta\le1$, $|h(u,z)|\le\int_u^1v^{-1}dv=\log(1/u)$. Because
$U\sim U(0,1)$, $Eh^2\le E(\log U)^2=2$. Next, $E\{Z(\rho(S)-M)\}=\pi M-\pi M=0$. Also
$Eh=E\bigl[Z'\{a(S')-\rho(S')b(S')\}/b(S')\bigr]=0$, after taking the expectation over $(S,Z)$
first, because $a-\rho b\equiv0$. Hence $E\psi=0$.

(ii) Write $h(x)=Ek(X',x)$ with $k(x',x)=z'(z-\rho(s'))\1(s'<s)/b(s')$. Then
$Eh^2=E\{k(X',X)k(X'',X)\}$. Fix $X'$ and $X''$, let $s^*=\max(S',S'')$, and write
$\rho',\rho'',\rho^*$ for $\rho$ at $S',S'',s^*$. Since $Z^2=Z$,
\[
  E\{(Z-\rho')(Z-\rho'')\1(S>s^*)\}=a(s^*)(1-\rho'-\rho'')+\rho'\rho''b(s^*)
  =b(s^*)\{\rho^*(1-\rho'-\rho'')+\rho'\rho''\}.
\]
If $s^*=S''$ then $\rho^*=\rho''$, and the right side is $b(S'')\rho''(1-\rho'')$: the terms
involving $\rho'$ cancel. The case $s^*=S'$ is symmetric. Multiplying by
$Z'Z''/\{b(S')b(S'')\}$ and taking expectations gives (ii).
\end{proof}

\section{Proof of the worst-case bounds, via a representation that does not depend on $\pi$}\label{sec:worst-proofs}

\emph{Recall levels.} For $q\in(0,1)$ let $s_q=Q_1(1-q)$ be the score at which the recall is $q$, that is $P(S>s_q\mid Z=1)=q$; the
positives scored above $s_q$ are the top share $q$ of the positives. The precision there is the precision--recall curve of
Definition~\ref{def:metrics},
\[
  r(q)=\mathrm{PR}(q)=P(Z=1\mid S>s_q)=\frac{P(Z=1,\ S>s_q)}{P(S>s_q)},
\]
a function from $(0,1)$ to $[0,1]$ with $\int_0^1r(q)\,dq=\mathrm{AP}=M$. For a positive, its own recall level is $q=1-F_1(S)$, which is uniform
on $(0,1)$ given $Z=1$, since $F_1$ is continuous under \ref{A2}.

\begin{proposition}[The variance as a functional of the precision--recall curve]\label{prop:J}
Assume \ref{A1}--\ref{A2}. For $P\in\mathcal P$, let $r=\mathrm{PR}_P$ be as above, and let $A(q)=\int_q^1r(q')q'^{-1}dq'$ and $h_1(q)=\int_q^1r(1-r)(q')q'^{-1}dq'$. Then
\[
  P(Z=1)\,\sigma_P^2=J(r):=\int_0^1(r-M)^2dq+2\int_0^1\bigl\{(r-M)h_1+r(1-r)A\bigr\}dq .
\]
\end{proposition}

\begin{proof}
Write $\pi=P(Z=1)$ and $\sigma^2=\sigma_P^2$. For a positive with score $s$, its recall level is $q=1-F_1(s)=a(s)/\pi$, so $s=s_q$ and
$r(q)=\rho(s)$. In the tail coordinate $u=b(s)$ (Definition~\ref{def:u}), $a(u)=\pi q$ and $\rho(u)=a(u)/u$, so $u=\pi q/r(q)$. We have $\pi\sigma^2=\pi^{-1}E\{(Z(\rho-M)+h)^2\}
=\pi^{-1}\{E[Z(\rho-M)^2]+2E[Z(\rho-M)h(S,1)]+Eh^2\}$. On the support of the positives,
$\eta(v)\,dv=\pi\,dq'$ and $1/v=r(q')/(\pi q')$. Hence $\eta(v)v^{-1}dv=r(q')q'^{-1}dq'$, and
$E\{Zf(U)\}=\pi\int_0^1f\,dq$. This gives
\begin{itemize}[nosep]
\item $E[Z(\rho-M)^2]=\pi\int(r-M)^2\,dq$;
\item $h(u,1)=\int_u^1(1-\rho)\eta\,v^{-1}dv=h_1(q)$;
\item $E[Z(\rho-M)h(S,1)]=\pi\int(r-M)h_1\,dq$.
\end{itemize}
In Lemma~\ref{lem:h}(ii), $S'<S''$ means $q'>q''$, and $1/b(S')=r(q')/(\pi q')$. Therefore
$Eh^2=2\pi\int_0^1r(q'')\{1-r(q'')\}A(q'')\,dq''$.
\end{proof}

\begin{remark}
$P(Z=1)\,\sigma_P^2$ depends on $P$ only through its precision--recall curve. The proof of Theorem~\ref{thm:worst}(i) bounds $J(r)$
using only $0\le r\le1$ and $M=\int_0^1r\,dq$, so the bound holds for every prevalence.
\end{remark}

\begin{proof}[Proof of Theorem~\ref{thm:worst}(i)]
By Proposition~\ref{prop:J}, $P(Z=1)\,\sigma_P^2=J(r)$ with $r=\mathrm{PR}_P$. We bound $J(r)$ for every $r:(0,1)\to[0,1]$ with $\int_0^1r\,dq=M$.

\emph{Step 1: rewrite $J$.} Let $\bar R(q)$ and $\bar W(q)$ be the means of $r$ and $r^2$ over
$(0,q)$. By Fubini,
\[
  \int_0^1(r-M)h_1\,dq=\int_0^1\frac{r(1-r)}{q}\int_0^q(r-M)\,dq''\,dq=\int_0^1r(1-r)(\bar R-M)\,dq,
\]
\[
  \int_0^1r(1-r)A\,dq=\int_0^1\frac{r}{q}\int_0^qr(1-r)\,dq''\,dq=\int_0^1r(\bar R-\bar W)\,dq .
\]
Adding these, and using $(1-r)\bar R+\bar R=(2-r)\bar R$,
\[
  J=\int_0^1(r-M)^2\,dq+2\int_0^1r\bigl\{(2-r)\bar R-\bar W-(1-r)M\bigr\}dq .
\]

\emph{Step 2: bound the bracket at each $q$.} By Cauchy--Schwarz, $\bar W\ge\bar R^2$. For every
$x$, $(2-r)x-x^2\le(1-r/2)^2$, with equality at $x=1-r/2$. Hence the bracket is at most
$(1-r/2)^2-(1-r)M$. Since $\int(r-M)^2=\int r^2-M^2$,
\begin{gather*}
  J\le\int_0^1\phi_M\{r(q)\}\,dq-M^2,\\
  \phi_M(r)=r^2+2r(1-\tfrac r2)^2-2Mr(1-r)=\tfrac12r^3+(2M-1)r^2+2(1-M)r .
\end{gather*}

\emph{Step 3: bound $\phi_M$ by a linear function.} Write $\phi_M(r)=r\chi(r)$, with
$\chi(r)=\tfrac12r^2+(2M-1)r+2(1-M)$. Then $\chi$ is convex, with $\chi(0)=2(1-M)$ and $\chi(1)=\tfrac32$.
\begin{itemize}
\item If $M\ge\tfrac14$: $\tfrac32r-\phi_M(r)=r(1-r)\{2M-\tfrac12(1-r)\}\ge0$ for $r\in[0,1]$. Hence
  $J\le\tfrac32\int r-M^2=\tfrac32M-M^2$, which is at most $\tfrac9{16}$, with the maximum at
  $M=\tfrac34$.
\item If $M<\tfrac14$: then $\chi\le\max\{\chi(0),\chi(1)\}=2(1-M)$, so $\phi_M\le2(1-M)r$ and
  $J\le2M-3M^2<\tfrac5{16}$.\qedhere
\end{itemize}
\end{proof}

\begin{proof}[Proof of Theorem~\ref{thm:worst}(ii)]
\emph{Construction.} Fix $\pi<1/(1+\kappa)$. By Remark~\ref{rem:assumptions}(ii), it suffices
to specify $\eta$ on $(0,1)$; the resulting distribution satisfies \ref{A1}--\ref{A2}. Let $u_1=\kappa\pi$, $u_2=(\kappa+\alpha)\pi$ and
$u_3=1-(1-\alpha)\pi$. In the tail coordinate, let:
\begin{itemize}[nosep]
\item $\eta=0$ on $(0,u_1]$: negatives at the top;
\item $\eta=1$ on $(u_1,u_2]$: a share $\alpha$ of the positives;
\item $\eta=0$ on $(u_2,u_3]$: the remaining negatives;
\item $\eta=1$ on $(u_3,1]$: the other positives.
\end{itemize}
Then $\rho=0$ on the first block, $\rho(v)=1-u_1/v$ on the second, $\rho(v)=\alpha\pi/v$ on the
third, and $\rho(v)=1-(1-\pi)/v$ on the fourth. Figure~\ref{fig:lb} shows the blocks. The precision--recall curve is $r(q)=q/(q+\kappa)$ for recall $q\le\alpha$, and
$r(q)\approx\pi q$ for $q>\alpha$, so that $M\approx\alpha-\kappa\log(1+\alpha/\kappa)=M^\circ$.

\begin{figure}[ht]\centering
\includegraphics[width=\textwidth]{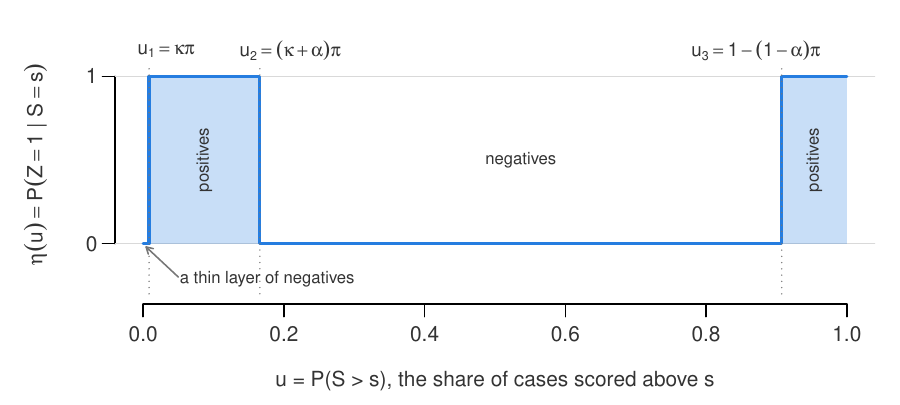}
\caption{The construction in the proof of Theorem~\ref{thm:worst}(ii): $P(Z=1\mid S=s)$ against $u=P(S>s)$, the share of cases
scored above $s$, at the maximizer $\kappa=0.0335$, $\alpha=0.630$, drawn at $\pi=0.25$ for visibility (the proof lets $\pi\to0$). From the top
scores down: a thin layer of negatives (mass $\kappa\pi$), a share $\alpha$ of the positives (mass $\alpha\pi$), almost all the negatives, and the
other positives (mass $(1-\alpha)\pi$).}\label{fig:lb}
\end{figure}

\emph{The influence function on each block.} By Proposition~\ref{prop:if-u}, and writing
$c=\int_{u_3}^1\rho\,v^{-1}dv=\log(1/u_3)-(1-\pi)(1/u_3-1)$:
\begin{align*}
  \pi\psi&=\pi-M && \text{on the fourth block (no negatives below it)},\\
  \pi\psi&=\pi-M+\int_{u_2}^{u_3}\frac{\alpha\pi}{v^2}dv\\
  &=\pi-M+\frac{\alpha}{\kappa+\alpha}-\frac{\alpha\pi}{u_3}
    && \text{on the second block},\\
  \pi\psi&=-c && \text{on the third block},\\
  \pi\psi&=-\int_{u_1}^{u_2}\frac{1-u_1/v}{v}dv-c\\
  &=-\Bigl(\ell-\frac{\alpha}{\kappa+\alpha}\Bigr)-c
    && \text{on the first block}.
\end{align*}
Moreover
$M=\pi^{-1}\bigl\{\int_{u_1}^{u_2}(1-u_1/v)\,dv+\int_{u_3}^1(1-(1-\pi)/v)\,dv\bigr\}
=\alpha-\kappa\ell+(1-\alpha)-\pi^{-1}(1-\pi)\log(1/u_3)$.

\emph{Limit $\pi\to0$.} As $\pi\to0$: $\pi^{-1}\log(1/u_3)\to1-\alpha$, so $M\to M^\circ$; $c=O(\pi^2)$;
and $\alpha\pi/u_3\to0$. Weighting each block by its mass,
\begin{align*}
  \pi\sigma^2=\pi^{-1}E(\pi\psi)^2
  &=\alpha\Bigl(\pi-M+\tfrac{\alpha}{\kappa+\alpha}-\tfrac{\alpha\pi}{u_3}\Bigr)^2
  +(1-\alpha)(\pi-M)^2\\
  &\quad+\kappa\Bigl(\ell-\tfrac{\alpha}{\kappa+\alpha}+c\Bigr)^2+\pi^{-1}(1-\pi-\kappa\pi)c^2
  \ \longrightarrow\ f(\kappa,\alpha).
\end{align*}
Hence $\Psi_1\ge f(\kappa,\alpha)$ for every $(\kappa,\alpha)$. The numerical maximization of
$f$ is two-dimensional and elementary. The case $\alpha=1$ is the configuration without a
fourth block, and its value does not depend on $\pi$.
\end{proof}

\begin{proof}[Proof of Theorem~\ref{thm:worst}(iii)]
The display combines (i) and (ii). For the second statement put $c(\pi)=\pi\sup_{P\in\mathcal P(\pi)}\sigma_P^2$.
\begin{enumerate}[label=(\arabic*),nosep]
\item Fix $(\kappa,\alpha)$. For every $\pi<1/(1+\kappa)$, the distribution $P_\pi$ of (ii) lies in $\mathcal P(\pi)$, so $c(\pi)\ge\pi\sigma^2_{P_\pi}$.
\item Let $\pi\to0$: $\pi\sigma^2_{P_\pi}\to f(\kappa,\alpha)$, so $\liminf_{\pi\to0}c(\pi)\ge f(\kappa,\alpha)$.
\item The left side does not depend on $(\kappa,\alpha)$, so $\liminf_{\pi\to0}c(\pi)\ge\sup_{\kappa,\alpha}f=0.35374\ldots$
\end{enumerate}
Finally, by the definition of $\liminf$ there is $\pi_0>0$ with $c(\pi)\ge0.35374/2$ for all $0<\pi<\pi_0$. Then
$\sup_{P\in\mathcal P}\sigma_P^2\ge\sup_{P\in\mathcal P(\pi)}\sigma_P^2=c(\pi)/\pi\ge0.17687/\pi$ for every such $\pi$, and the right side tends to $\infty$ as
$\pi\to0$; so $\sup_{P\in\mathcal P}\sigma_P^2=\infty$.
\end{proof}

\section{A self-contained proof of Theorem~\ref{thm:ap-eps}}\label{app:Dprime}

This appendix proves Theorem~\ref{thm:ap-eps} from the model on $(S,Z)$, with every symbol defined before it is
used. It writes $q$ for $q_\xi$, and $\Lambda_\xi$ for the extension of $\varphi'_\xi$ to all cadlag pairs, which the proof in
Appendix~\ref{sec:ap-eps} also denotes $\varphi'_\xi$. The point it settles is that $\varphi'_\xi$ is a Hadamard derivative only for
continuous directions, while it is evaluated at the one-observation direction $\delta_x-H$, which has a jump. The
gap is stated in formulas in Section~\ref{sec:gap}, once all its symbols are defined, and closed in
Sections~\ref{sec:steps12}--\ref{sec:concl}. Only the first part of Theorem~20.8 of van der Vaart (1998) is used.

\subsection{The model}\label{sec:model}

\subsubsection*{General notation}
\begin{itemize}[nosep]
\item $\Rbar=[-\infty,\infty]$, the real line with its two end points.
\item $\1(A)$ is the indicator: $1$ if the statement $A$ is true, $0$ otherwise.
\item $P$ is probability and $E$ is expectation.
\item $s\wedge t=\min(s,t)$.
\item For a function $f$ on $\Rbar$, $f(t-)=\lim_{u\uparrow t}f(u)$ is its left limit at $t$, when it exists.
\item ``Borel'' (for a function) means measurable, so that its integrals and expectations are defined.
\end{itemize}

\subsubsection*{Data}
One observation is a pair $X=(S,Z)$:
\begin{itemize}[nosep]
\item $S\in\mathbb R$ is the \emph{score} that a classifier gives to an item (a higher score means ``more likely positive'');
\item $Z\in\{0,1\}$ is the \emph{label}: $Z=1$ for a positive item, $Z=0$ for a negative item.
\end{itemize}
The data are $n$ observations $X_i=(S_i,Z_i)$, $i=1,\dots,n$. The number of positives is $n_1=\sum_{i=1}^nZ_i$.
A generic possible \emph{value} of $X$ is written $x=(s,z)$, with $s$ a real number and $z\in\{0,1\}$. The letters $t$ and $u$ always
denote \emph{thresholds} on the score scale (points of $\Rbar$), and $j,k\in\{0,1\}$ always denote label values. The prevalence is
$\pi=P(Z=1)$.

\subsubsection*{Population quantities, all as probabilities about $(S,Z)$}
Fix a number $\xi\in(0,1)$, the \emph{recall level} at which average precision is truncated.

\begin{center}\small
\begin{tabular}{@{}llp{5.2cm}@{}}
\toprule
Symbol & Definition & Meaning\\\midrule
$H_j(t)$ & $P(Z=j,\ S\le t)$ & sub-distribution function of label $j$\\
$H$ & $(H_1,H_0)$ & the pair; $H_1(\infty)=\pi$, $H_0(\infty)=1-\pi$\\
$F(t)$ & $H_1(t)+H_0(t)=P(S\le t)$ & cdf (distribution function) of the score\\
$F_1(t)$ & $H_1(t)/\pi=P(S\le t\mid Z=1)$ & cdf of the score of a positive\\
$f_1(t)$ & $F_1'(t)$, where it exists & density of the score of a positive\\
$T_j(t)$ & $H_j(\infty)-H_j(t)=P(Z=j,\ S>t)$ & upper tail of label $j$\\
$b(t)$ & $T_1(t)+T_0(t)=P(S>t)$ & share of items scored above $t$\\
$\rho(t)$ & $T_1(t)/b(t)=P(Z=1\mid S>t)$ & \emph{precision} when items with $S>t$ are flagged\\
$q=q_\xi$ & $F_1(q)=1-\xi$, i.e.\ $P(S>q\mid Z=1)=\xi$ & cut at which the \emph{recall} is $\xi$\\
$\AP_\xi$ & $E\{\rho(S)\1(S\le q)\mid Z=1\}$ & truncated average precision\\
\bottomrule
\end{tabular}
\end{center}
At the end points, $H_j(-\infty)=0$, $b(-\infty)=1$ and $\rho(-\infty)=\pi$.

\paragraph{Integrals against $dH_1$, $dF$, $d\rho$.} A nondecreasing right-continuous function $G$ on $\Rbar$ defines a measure $dG$ with
$dG((u,t])=G(t)-G(u)$ (the Lebesgue--Stieltjes measure); a difference of two such functions defines a finite \emph{signed}
measure in the same way. $\int_{(-\infty,q]}f\,dG$ is the integral of $f$ over the set $(-\infty,q]$ with respect to $dG$. In particular
$dH_1(t)=P(Z=1,\ S\in dt)$, so for any bounded Borel $f$
\begin{equation}\label{eq:EdH}
  \int f\,dH_1=E\{Z\,f(S)\},\qquad\text{and so}\qquad \AP_\xi=\frac1\pi\int_{(-\infty,q]}\rho\,dH_1 .
\end{equation}
A measure has an \emph{atom} at $t$ if it gives positive mass to the single point $\{t\}$; $dG$ has an atom at $t$ iff $G(t)\ne G(t-)$.
For a signed measure $\mu$, $|\mu|$ is its total-variation measure ($\mu=\mu^+-\mu^-$ with $\mu^\pm\ge0$ minimal, $|\mu|=\mu^++\mu^-$).

\subsubsection*{Assumptions}
\begin{itemize}[nosep]
\item[(A1)] The pairs $(S_i,Z_i)$ are i.i.d.\ (independent, each with the distribution of $(S,Z)$), and $0<\pi<1$.
\item[(A2)] $F$ is continuous: $P(S=t)=0$ for every $t$ (no ties).
\item[(A3)] $F_1$ is differentiable at $q$, with $f_1(q)>0$.
\end{itemize}
(A1)--(A2) are those of Definition~\ref{def:assumptions}, and (A3) is the assumption of Theorem~\ref{thm:ap-eps}; here it is used only in Steps~(3)--(4) of the proof of Proposition~\ref{prop:hadamard}.

\subsection{Function spaces and directions}\label{sec:spaces}

\begin{definition}[Cadlag pairs and the sup norm]
A function on $\Rbar$ is \emph{cadlag} if it is right-continuous and has a left limit $f(t-)$ at every $t$. Each cadlag function on
$\Rbar$ is bounded and Borel. $D$ is the set of pairs $h=(h_1,h_0)$ of cadlag functions on $\Rbar$, with the \emph{sup norm}
\[
  \|h\|=\max_{j=0,1}\ \sup_{t\in\Rbar}|h_j(t)| .
\]
$\|h_n-h\|\to0$ means uniform convergence of both components.
\end{definition}

\begin{definition}[Directions and their pieces]
An element $h\in D$ used as a perturbation of $H$ (we look at $H+\varepsilon h$ for small numbers $\varepsilon$) is called a \emph{direction}.
For a direction $h$ write
\begin{gather*}
  h_+=h_1+h_0,\quad \tau_j(t)=h_j(\infty)-h_j(t)\ (\text{upper tail of }h_j),\\
  \tau_+=\tau_1+\tau_0,\quad g_1=\frac{h_1-F_1h_1(\infty)}{\pi}.
\end{gather*}
\end{definition}
$g_1$ is the change in $F_1=H_1/H_1(\infty)$ when $H$ moves in the direction $h$: the derivative of $G\mapsto G_1/G_1(\infty)$ at $H$.
Since $|h_j|\le\|h\|$ and $0\le F_1\le1$,
\begin{equation}\label{eq:elem}
  |\tau_j|\le2\|h\|,\qquad |\tau_+|\le4\|h\|,\qquad |g_1|\le\frac{|h_1|+|h_1(\infty)|}{\pi}\le\frac{2\|h\|}{\pi}.
\end{equation}

\begin{definition}[The one-observation direction]
For $x=(s,z)$ let
\[
  \delta_x=\bigl(z\1(s\le\cdot),\ (1-z)\1(s\le\cdot)\bigr)\in D,
\]
the value that $\widehat H$ of Section~\ref{sec:emp} would take if the sample consisted of the single point $x$. The
\emph{one-observation direction} is $\delta_x-H$, with components
\[
  h_j(t)=\1(z=j)\1(s\le t)-P(Z=j,\ S\le t),\qquad j=0,1.
\]
\end{definition}
Its pieces, computed from the definitions (using $T_1(t)-\rho(t)T_+(t)=0$, where $T_+=T_1+T_0=b$, for the second):
\begin{align}\label{eq:pieces}
\begin{split}
  \tau_j(t)&=\1(z=j)\1(s>t)-P(Z=j,\ S>t), \qquad
  \tau_1(t)-\rho(t)\tau_+(t)=\{z-\rho(t)\}\1(t<s),\\
  h_1(\infty)&=z-\pi,\qquad h_1(-\infty)=0, \qquad
  g_1(t)=z\{\1(s\le t)-F_1(t)\}/\pi .
\end{split}
\end{align}
Also $\|\delta_x-H\|\le1$. It \emph{jumps} at $s$: $h_j(s)-h_j(s-)=\1(z=j)$, a jump of size $1$ for $j=z$.

\begin{definition}[The tangent set]
\[
  \mathbb D_F=\{(u_1\circ F,\ u_0\circ F):\ u_0,u_1\ \text{continuous functions on }[0,1]\},
\]
where $(u\circ F)(t)=u(F(t))$ and $F(\pm\infty)$ is $0$ or $1$.
Under (A2), every element of $\mathbb D_F$ is a pair of continuous functions on $\Rbar$; so $\mathbb D_F\subset D$.
\end{definition}
Because of its jump, the one-observation direction is \emph{not} in $\mathbb D_F$.

\subsection{Empirical quantities and the functional}\label{sec:emp}

\paragraph{Empirical pair.} $\widehat H_j(t)=n^{-1}\sum_{i=1}^n\1(Z_i=j,\ S_i\le t)$ and $\widehat H=(\widehat H_1,\widehat H_0)\in D$. Directly from the definitions,
\begin{equation}\label{eq:avg}
  \widehat H-H=\frac1n\sum_{i=1}^n(\delta_{X_i}-H).
\end{equation}

\paragraph{Domain.} $\mathbb D_\varphi=\{G=(G_1,G_0)\in D:\ G_j\ \text{nondecreasing},\ G_j(-\infty)\ge0,\ G_1(\infty)+G_0(\infty)\le1\}$. It contains $H$ and $\widehat H$.

\paragraph{The functional.} For $G\in\mathbb D_\varphi$ put $G_+=G_1+G_0$,
\[
  \rho_G(t)=\frac{G_1(\infty)-G_1(t)}{G_+(\infty)-G_+(t)}\ (0/0:=0),\qquad Q_1^G(v)=\inf\Bigl\{t:\frac{G_1(t)}{G_1(\infty)}\ge v\Bigr\},
\]
\[
  \varphi_\xi(G)=\frac1{G_1(\infty)}\int_{(-\infty,\,Q_1^G(1-\xi)]}\rho_G\,dG_1 .
\]
So $\rho_G$ is the precision computed from $G$, and $Q_1^G(1-\xi)$ is the cut at recall $\xi$ computed from $G$. Then $\rho_H=\rho$,
$Q_1^H(1-\xi)=q$ and, by \eqref{eq:EdH}, $\varphi_\xi(H)=\AP_\xi$. $\varphi_\xi(\widehat H)$ is the \emph{plug-in} estimator.

\paragraph{The estimator.} Let $k=\lfloor\xi n_1\rfloor$ ($\lfloor\cdot\rfloor$: integer part), and let
$\widehat\rho(v)=\sum_jZ_j\1(S_j\ge v)/\sum_j\1(S_j\ge v)$ be the estimated precision at $v$, counting $S_j\ge v$. Let
$\widehat F_1(t)=\widehat H_1(t)/\widehat H_1(\infty)$, $\widehat q=Q_1^{\widehat H}(1-\xi)=\inf\{t:\widehat F_1(t)\ge1-\xi\}$, and $\mathcal K=\{i:\ Z_i=1,\ S_i\le\widehat q\}$. Then
\[
  \widehat\AP_\xi=\frac1{n_1}\sum_{i\in\mathcal K}\widehat\rho(S_i).
\]

\begin{lemma}[The estimator is the plug-in, up to $\{1+\log(n_1/(k+1))\}/n_1$]\label{lem:plugin}
Under (A1)--(A2), on the event $n_1\ge1$, with probability one,
$0\le\widehat\AP_\xi-\varphi_\xi(\widehat H)\le n_1^{-1}\sum_{j=k+1}^{n_1}1/j\le\{1+\log(n_1/(k+1))\}/n_1$, which is $(1+\log n_1)/n_1$ for $\xi=0$
and less than $\{1+\log(1/\xi)\}/n_1$ for $\xi>0$. Hence $\sqrt n\{\widehat\AP_\xi-\varphi_\xi(\widehat H)\}\to0$ in probability, and it suffices
to study $\varphi_\xi(\widehat H)$.
\end{lemma}
\begin{proof}
By (A2) the scores are distinct with probability one. $\widehat F_1$ jumps by $1/n_1$ at each positive score, so $\widehat q$ is the
$\lceil(1-\xi)n_1\rceil$-th smallest positive score, and $\lceil(1-\xi)n_1\rceil=n_1-k$. So $\mathcal K$ is the set of positives other than the $k$ highest.
Since $\widehat H_1(\infty)=n_1/n$ and $d\widehat H_1$ puts mass $1/n$ at each positive score,
\[
  \varphi_\xi(\widehat H)=\frac1{n_1}\sum_{i\in\mathcal K}\rho_{\widehat H}(S_i),\qquad
  \rho_{\widehat H}(v)=\frac{\sum_jZ_j\1(S_j>v)}{\sum_j\1(S_j>v)} ,
\]
while $\widehat\rho$ counts $S_j\ge v$. For $i\in\mathcal K$ let $B'=\sum_j\1(S_j>S_i)$ and $A'=\sum_jZ_j\1(S_j>S_i)$. Since $Z_i=1$,
$\widehat\rho(S_i)=(A'+1)/(B'+1)$ and $\rho_{\widehat H}(S_i)=A'/B'$, so
\[
  \widehat\rho(S_i)-\rho_{\widehat H}(S_i)=\frac{(A'+1)B'-A'(B'+1)}{B'(B'+1)}=\frac{B'-A'}{B'(B'+1)}\in\Bigl[0,\frac1{B'+1}\Bigr],
\]
because $0\le B'-A'\le B'$. If $S_i$ is the $j$-th highest positive score, so that $j\ge k+1$ for $i\in\mathcal K$, the $j-1$ positives above
it are among the $B'$ cases above it. So $B'\ge j-1$, and the term is at most $1/j$. (For $j=1$, $B'=0$; with $0/0=0$ its term is
$1=1/j$.) Averaging over $\mathcal K$,
\[
  0\le\widehat\AP_\xi-\varphi_\xi(\widehat H)\le\frac1{n_1}\sum_{j=k+1}^{n_1}\frac1j\le\frac{1+\log\{n_1/(k+1)\}}{n_1}.
\]
Here
\[
  \sum_{j=k+1}^{n_1}\frac1j=\frac1{k+1}+\sum_{j=k+2}^{n_1}\frac1j\le1+\int_{k+1}^{n_1}\frac{dx}x=1+\log\frac{n_1}{k+1},
\]
because $1/(k+1)\le1$ and, for each $j\ge2$, $1/j\le\int_{j-1}^j dx/x$ (as $1/x\ge1/j$ for $x\le j$); the intervals $[j-1,j]$,
$j=k+2,\dots,n_1$, make up $[k+1,n_1]$. For $\xi=0$ the bound is $(1+\log n_1)/n_1$. For $\xi>0$, $k+1>\xi n_1$, so $n_1/(k+1)<1/\xi$ and the
bound is less than $\{1+\log(1/\xi)\}/n_1=O_p(1/n)$. The bound holds also for $\xi=0$, that is, for $\widehat\AP$ itself.
By (A1), $n_1/n\to\pi>0$ with probability one; so $n_1\ge1$ for all large $n$, and $0\le\sqrt n\{\widehat\AP_\xi-\varphi_\xi(\widehat H)\}\le\sqrt n(1+\log n)/n_1\to0$,
with probability one, hence in probability.
\end{proof}

\subsection{Two properties of $\rho$ and $b$}

\begin{lemma}\label{lem:rho}
Under (A1)--(A2), let $u\in\Rbar$ with $b(u)>0$.
\begin{enumerate}[label=(\alph*),nosep]
\item $b(t)\ge b(q)\ge\pi\xi$ for $t\le q$. There is $\nu>0$ with $b(q+\nu)>0$.
\item $H_j$, $T_j$, $b$, $F$ are continuous; $\rho$ is continuous on $[-\infty,u]$; $0\le\rho\le1$. The measures $dH_1$, $dF$, $d\rho$ have no atoms.
\item On $[-\infty,u]$, $\rho$ has bounded variation: for every partition $-\infty=t_0<t_1<\dots<t_m=u$,
  \[
    \sum_{i=1}^m|\rho(t_i)-\rho(t_{i-1})|\le\log\frac1{b(u)} ;\qquad\text{for $u=q$ this is}\ \le\log\frac1{\pi\xi}.
  \]
  Hence $d\rho$ is a finite signed measure on $(-\infty,u]$, with
  \[
    \int_{(-\infty,u]}d|\rho|:=|d\rho|\bigl((-\infty,u]\bigr)\le\log\{1/b(u)\}.
  \]
\end{enumerate}
\end{lemma}
\begin{proof}
(a) $b$ is nonincreasing, and $b(q)=P(S>q)\ge P(Z=1,S>q)=\pi\{1-F_1(q)\}=\pi\xi>0$. As $b$ is continuous by (b), $b(q+\nu)>0$ for small $\nu>0$.

(b) $H_j(t)-H_j(t-)=P(Z=j,S=t)\le P(S=t)=0$ by (A2), so $H_j$, and hence $T_j$, $b$, $F$, are continuous, and $dH_1$, $dF$ have no
atoms. $\rho=T_1/b$ is a ratio of continuous functions with $b\ge b(u)>0$ on $[-\infty,u]$, so it is continuous there, and $d\rho$ has no
atoms. $0\le T_1\le b$ gives $0\le\rho\le1$.

(c) \emph{One increment.} Take $s<t\le u$ and put
\[
  \Delta=F(t)-F(s)=P(s<S\le t),\qquad\Delta_1=H_1(t)-H_1(s)=P(Z=1,\ s<S\le t),
\]
so $0\le\Delta_1\le\Delta$.
Since $b=1-F$ and $T_1=\pi-H_1$, we have $b(s)=b(t)+\Delta$ and $T_1(s)=T_1(t)+\Delta_1$. Hence
\[
  \rho(t)-\rho(s)=\frac{T_1(t)b(s)-T_1(s)b(t)}{b(s)b(t)}=\frac{T_1(t)\Delta-\Delta_1b(t)}{b(s)b(t)}=\frac{\rho(t)\Delta-\Delta_1}{b(s)} .
\]
Because $0\le\rho(t)\le1$ and $0\le\Delta_1\le\Delta$, the numerator lies in $[-\Delta,\Delta]$, so $|\rho(t)-\rho(s)|\le\{F(t)-F(s)\}/b(s)$.

\emph{A partition.} Let $-\infty=t_0<\dots<t_m=u$ and $v_i=F(t_i)$, so $b(t_i)=1-v_i$ and $v_0=F(-\infty)=0$. Using $(a-c)/a\le\log(a/c)$ for
$a\ge c>0$ (because $\log(a/c)=\int_c^a dx/x\ge\int_c^a dx/a=(a-c)/a$, as $1/x\ge1/a$ for $x\le a$), with $a=1-v_{i-1}$ and $c=1-v_i$,
\[
  \sum_i|\rho(t_i)-\rho(t_{i-1})|\le\sum_i\frac{v_i-v_{i-1}}{1-v_{i-1}}\le\sum_i\log\frac{1-v_{i-1}}{1-v_i}=\log\frac1{1-F(u)}=\log\frac1{b(u)} ,
\]
since the sum telescopes; for $u=q$, $b(q)\ge\pi\xi$ by (a). No limit is taken, and no quotient rule is needed.

\emph{The measure.} A right-continuous function of bounded variation is the difference of two nondecreasing right-continuous
functions (its positive and negative variations), so $d\rho$ is a finite signed measure on $(-\infty,u]$, and $|d\rho|$ of an interval
$(v,t]$ is at most the supremum of the sums above taken over partitions of $[v,t]$. So $|d\rho|((-\infty,u])\le\log\{1/b(u)\}$.
\end{proof}

\subsection{Hadamard differentiability of $\varphi_\xi$}\label{sec:hadamard}

\begin{definition}[Hadamard differentiability, tangentially]
Let $\mathbb D$ and $\mathbb E$ be normed spaces, $\phi$ a map defined on a subset $\mathbb D_\phi\subset\mathbb D$ with values in $\mathbb E$, $\theta\in\mathbb D_\phi$, and $\mathbb D_0\subset\mathbb D$.
$\phi$ is \emph{Hadamard differentiable at $\theta$ tangentially to $\mathbb D_0$} if there is a continuous linear map $\phi'_\theta:\mathbb D_0\to\mathbb E$, the
\emph{derivative}, with
\begin{gather*}
  \frac{\phi(\theta+t_nh_n)-\phi(\theta)}{t_n}\to\phi'_\theta(h)\\
  \text{whenever } t_n\to0\ (t_n\ne0),\ \|h_n-h\|\to0,\ h\in\mathbb D_0,\ \theta+t_nh_n\in\mathbb D_\phi .
\end{gather*}
\emph{In all directions} means tangentially to $\mathbb D_0=\mathbb D$.
\end{definition}
The directions $h_n$ may lie anywhere in $\mathbb D$; only their limit $h$ must lie in $\mathbb D_0$. The derivative is defined only on $\mathbb D_0$.
(Here $\mathbb D_0$ need only be a set; when it is a linear space, ``linear'' has its usual meaning, as for $\mathbb D_F$.)

\paragraph{Notation for the building blocks.} For a set $\mathcal T$, $\ell^\infty(\mathcal T)$ is as in Section~\ref{sec:concl} (bounded real functions on $\mathcal T$, sup norm).
For $-\infty\le a<a'\le\infty$, $D[a,a']$ is the space of real cadlag functions on $[a,a']$, with the sup norm, and $BV_M[a,a']$ its subset of
functions of total variation at most $M$. (So $D$ of Section~\ref{sec:spaces} is $D[-\infty,\infty]^2$.) For a point $t_0$, $\mathcal C_{t_0}$ is the set of
functions continuous at $t_0$. Products of spaces carry the maximum of the component norms, so convergence in a product is
convergence of each component, and a map into a product is Hadamard differentiable if and only if each component is, with the
pair of component derivatives as its derivative.

\begin{lemma}[Building blocks]\label{lem:blocks}
The following maps are Hadamard differentiable in the sup norm, with the derivatives shown.
\begin{enumerate}[label=(\roman*)]
\item \emph{Products and ratios.} On $\ell^\infty(\mathcal T)$, the product $(x,y)\mapsto xy$ at every $(x,y)$, in all directions, with derivative
  $(x',y')\mapsto x'y+xy'$; and the ratio $(x,y)\mapsto x/y$, on $\{\inf_{\mathcal T}|y|>0\}$, at $(x,y)$ with $\inf_{\mathcal T}|y|\ge c>0$, in all directions,
  with derivative $(x',y')\mapsto(x'y-xy')/y^2$. If $\mathcal T$ is an interval of $\Rbar$ and $x$, $y$ are cadlag, so are $xy$ and $x/y$. In particular
  the \emph{normalization} $G\mapsto G_1/G_1(\infty)$, at $H$ (where $H_1(\infty)=\pi>0$), has derivative $h\mapsto g_1=\{h_1-F_1h_1(\infty)\}/\pi$.
\item \emph{Integration (Wilcoxon) map.} For $M<\infty$, the map $\vartheta(A,B)=\int_{(a,\cdot]}A\,dB$ from $D[a,a']\times BV_M[a,a']$ into $D[a,a']$, at
  $(A,B)$ with $\int_{(a,a']}|dA|<\infty$, in all directions of $D[a,a']\times D[a,a']$. The derivative is
  $(\alpha,\beta)\mapsto\int_{(a,\cdot]}\alpha\,dB+\int_{(a,\cdot]}A\,d\beta$, where
  \[
    \int_{(a,t]}A\,d\beta:=(A\beta)(t)-(A\beta)(a)-\int_{(a,t]}\beta_-\,dA
  \]
  and $\beta_-(t)=\beta(t-)$ is the left-continuous version of $\beta$. Evaluating at $t=a'$ gives the same for $(A,B)\mapsto\int_{(a,a']}A\,dB$ into $\mathbb R$.
\item \emph{Quantile.} $G\mapsto G^{-1}(p)=\inf\{t:G(t)\ge p\}$, at a cdf $G$ that is differentiable at $t_0=G^{-1}(p)$ with $G'(t_0)>0$, tangentially
  to $\mathcal C_{t_0}$. The derivative is $g\mapsto-g(t_0)/G'(t_0)$.
\item \emph{Evaluation.} $(G,t)\mapsto G(t)$, at $(G,t_0)$ with $t_0$ an interior point of the interval on which $G$ is defined and $G$ differentiable
  at $t_0$, tangentially to $\mathcal C_{t_0}\times\mathbb R$. The derivative is $(g,\dot t)\mapsto g(t_0)+G'(t_0)\dot t$.
\item \emph{Chain rule.} If $\chi$ is Hadamard differentiable at $\theta$ tangentially to $\mathbb D_0$, and $\vartheta$ is Hadamard differentiable at
  $\chi(\theta)$ tangentially to a set that contains $\chi'_\theta(\mathbb D_0)$, then $\vartheta\circ\chi$ is Hadamard differentiable at $\theta$ tangentially to
  $\mathbb D_0$, with derivative $\vartheta'_{\chi(\theta)}\circ\chi'_\theta$.
\end{enumerate}
\end{lemma}
\begin{proof}
(i) Let $t\to0$, $\|x_t-x'\|\to0$ and $\|y_t-y'\|\to0$, so that $\|x_t\|$ and $\|y_t\|$ are bounded. For the product,
$\{(x+tx_t)(y+ty_t)-xy\}/t=x_ty+xy_t+tx_ty_t$, at distance at most $\|x_t-x'\|\|y\|+\|x\|\|y_t-y'\|+t\|x_t\|\|y_t\|\to0$ from $x'y+xy'$. For the ratio,
$\|ty_t\|\to0$, so $|y+ty_t|\ge c/2$ for small $t$, and $Q_t=\{(x+tx_t)/(y+ty_t)-x/y\}/t=(x_ty-xy_t)/\{y(y+ty_t)\}$ satisfies, with $Q=(x'y-xy')/y^2$,
\begin{align*}
  \|Q_t-Q\|&=\Bigl\|\frac{y^2(x_t-x')-xy(y_t-y')-ty_t(x'y-xy')}{y^2(y+ty_t)}\Bigr\|\\
  &\le\frac2{c^3}\bigl\{\|y\|^2\|x_t-x'\|+\|x\|\|y\|\|y_t-y'\|+t\|y_t\|(\|x'\|\|y\|+\|x\|\|y'\|)\bigr\}\to0 .
\end{align*}
Both derivatives are linear and bounded. If $x$ and $y$ are cadlag and $|y|\ge c$, then
\begin{gather*}
  \lim_{s\downarrow t}\frac xy(s)=\frac{x(t)}{y(t)},\qquad \lim_{s\uparrow t}\frac xy(s)=\frac{x(t-)}{y(t-)},\\
  \lim_{s\downarrow t}(xy)(s)=x(t)y(t),\qquad \lim_{s\uparrow t}(xy)(s)=x(t-)y(t-),
\end{gather*}
and $x(t-)/y(t-)$ is finite because $|y(t-)|\ge c$. Normalization is the ratio of the linear maps $G\mapsto G_1$ and $G\mapsto G_1(\infty)$ (the latter a constant
function on $\Rbar$), with $c=H_1(\infty)=\pi$, so by (v) its derivative is
\[
  h\mapsto\frac{h_1H_1(\infty)-H_1h_1(\infty)}{H_1(\infty)^2}=g_1 .
\]

(v) is van der Vaart (1998), Theorem~20.9. (ii) is the second part of van der Vaart and Wellner (1996), Lemma~3.9.17, which
treats the integral as a function of its upper limit, as (ii) does. (iii) is van der Vaart (1998), Lemma~21.3; see also van der
Vaart and Wellner (1996), Lemma~3.9.23 (the inverse of a distribution function) and Example~3.9.24 (the empirical quantile
process).

(iv) Let $\|g_t-g\|\to0$ and $\dot t_t\to\dot t$; since $t_0$ is interior, $t_0+t\dot t_t$ lies in the interval for small $t$. Then
$\{(G+tg_t)(t_0+t\dot t_t)-G(t_0)\}/t=g_t(t_0+t\dot t_t)+\{G(t_0+t\dot t_t)-G(t_0)\}/t$. The first term tends to $g(t_0)$, because
$|g_t(t_0+t\dot t_t)-g(t_0)|\le\|g_t-g\|+|g(t_0+t\dot t_t)-g(t_0)|$ and $g$ is continuous at $t_0$. The second equals $G'(t_0)\dot t_t+o(t\dot t_t)/t$, by
differentiability of $G$ at $t_0$, and tends to $G'(t_0)\dot t$ because $\dot t_t$ is bounded.
\end{proof}

\paragraph{Locality.} Hadamard differentiability at $H$ depends only on $\varphi_\xi$ near $H$, because $\|(H+t_nh_n)-H\|=t_n\|h_n\|\to0$. So it
suffices that the blocks of Lemma~\ref{lem:blocks} are defined, and the chain rule (v) applies, on $\mathbb D_\varphi\cap\mathcal U$ for a sup-norm
neighbourhood $\mathcal U$ of $H$ on which the denominators stay bounded below. For $G\in\mathbb D_\varphi$ (Section~\ref{sec:emp}),
$\mathrm{TV}(G_1)=G_1(\infty)-G_1(-\infty)\le G_1(\infty)+G_0(\infty)\le1$. Since $\mathbb D_\varphi\subset D\subset\ell^\infty(\Rbar)^2$, with the same norm, differentiability of
$\varphi_\xi$ as a map on $\mathbb D_\varphi\subset D$ and as a map on $\mathbb D_\varphi\subset\ell^\infty(\Rbar)^2$ are the same statement.

\begin{proposition}[Hadamard differentiability of $\varphi_\xi$]\label{prop:hadamard}
Under (A1), (A2), (A3), $\varphi_\xi:\mathbb D_\varphi\subset D\to\mathbb R$ is Hadamard differentiable at $H$ tangentially to $\mathbb D_F$, with derivative
\begin{equation}\label{eq:deriv-old}
  \varphi'_\xi(h)=\frac1\pi\Bigl\{\int_{(-\infty,q]}\frac{\tau_1-\rho\tau_+}{b}\,dH_1
  +\int_{(-\infty,q]}\rho\,dh_1-\pi\rho(q)g_1(q)-\AP_\xi h_1(\infty)\Bigr\},\qquad h\in\mathbb D_F,
\end{equation}
where $\tau_j$, $\tau_+$, $g_1$ are the pieces of $h$ (Section~\ref{sec:spaces}), and the integral against $dh_1$ is \emph{defined} by parts,
as in Lemma~\ref{lem:blocks}(ii):
\begin{equation}\label{eq:byparts}
  \int_{(-\infty,q]}\rho\,dh_1:=\rho(q)h_1(q)-\rho(-\infty)h_1(-\infty)-\int_{(-\infty,q]}h_{1}\,d\rho .
\end{equation}
\end{proposition}
\noindent\emph{Why the definition is needed.} An element of $\mathbb D_F$ is continuous but need not have bounded variation, so ``$dh_1$'' need not be a
measure. The right side of \eqref{eq:byparts} uses only the finite measure $d\rho$ (Lemma~\ref{lem:rho}(c)). (Lemma~\ref{lem:blocks}(ii) writes the left
limit $h_1(t-)$ in the last integral; since $d\rho$ has no atoms, this gives the same value.)

\begin{proof}
\emph{The composition.} By Lemma~\ref{lem:rho}(a) fix $\nu>0$ with $d:=b(\bar q)>0$, where $\bar q=q+\nu$. Take $\bar q>q$ with $b(\bar q)>0$, so
that the perturbed cut stays inside the interval while the denominator stays bounded below. All norms are sup norms, on
$[-\infty,\bar q]$ where indicated. With $T_j^G=G_j(\infty)-G_j$ and $T_+^G=T_1^G+T_0^G$ (so $\rho_G=T_1^G/T_+^G$, and $T_j^H=T_j$, $T_+^H=b$),
$\varphi_\xi$ is built in four steps:
\begin{enumerate}[label=(\arabic*),nosep]\setcounter{enumi}{1}
\item $G\mapsto(T_1^G,T_+^G,G_1)$, linear, $\mapsto(\rho_G,G_1)$, a ratio, $\mapsto K_G=\int_{(-\infty,\cdot]}\rho_G\,dG_1$, the Wilcoxon map;
\item $G\mapsto G_1/G_1(\infty)$, a normalization, $\mapsto q(G)=Q_1^G(1-\xi)$, a quantile;
\item $(K_G,q(G))\mapsto K_G(q(G))$, an evaluation;
\item $(K_G(q(G)),G_1(\infty))\mapsto K_G(q(G))/G_1(\infty)=\varphi_\xi(G)$.
\end{enumerate}

\emph{Continuity under (A2).} By Lemma~\ref{lem:rho}(b), $H_j$, $T_j$, $b$ and $F_1$ are continuous and $dH_1$ has no atoms, and every
$h=(u_1\circ F,u_0\circ F)\in\mathbb D_F$ is continuous, so its pieces $\tau_j$, $\tau_+$, $g_1$ are continuous. For $t\le\bar q$, $b(t)\ge d>0$. By
Lemma~\ref{lem:rho}(b)--(c) with $u=\bar q$, $\rho$ is continuous on $[-\infty,\bar q]$, $\rho(-\infty)=\pi$, and $\int_{(-\infty,\bar q]}d|\rho|\le\log(1/d)<\infty$.

\emph{Step (2): $G\mapsto K_G$.} Let $\mathcal U=\{G:\|G-H\|<d/8\}$. For $G\in\mathbb D_\varphi\cap\mathcal U$,
$\|T_+^G-b\|\le2\|G_+-H_+\|\le4\|G-H\|<d/2$, so $T_+^G\ge d/2$ on $[-\infty,\bar q]$.
\begin{itemize}[nosep]
\item \emph{Inner map} $\chi_A(G)=(\rho_G,G_1)$ on $[-\infty,\bar q]$. The map $G\mapsto(T_1^G,T_+^G,G_1)$ is linear, with norm at most $4$, so it is
  Hadamard differentiable in all directions and is its own derivative, $h\mapsto(\tau_1,\tau_+,h_1)$. The ratio of Lemma~\ref{lem:blocks}(i) at
  $(T_1,b)$, with $b\ge d$, is Hadamard differentiable in all directions, with derivative
  $(\tau_1,\tau_+)\mapsto(\tau_1b-T_1\tau_+)/b^2=(\tau_1-\rho\tau_+)/b$. By (v), $\chi_A$ is Hadamard differentiable with derivative
  $\chi_A'(h)=((\tau_1-\rho\tau_+)/b,\,h_1)$.
\item \emph{Values.} For $G\in\mathbb D_\varphi\cap\mathcal U$, $\rho_G=T_1^G/T_+^G$ is cadlag by (i), as $T_+^G\ge d/2$; $0\le\rho_G\le1$ since $0\le T_1^G\le T_+^G$;
  and $\mathrm{TV}(G_1)\le1$ (Locality). So $\chi_A(G)=(\rho_G,G_1)\in D[-\infty,\bar q]\times BV_1[-\infty,\bar q]$. For $h\in\mathbb D_F$, $\tau_j$, $h_1$, $\rho$ and
  $b\ge d$ are continuous, so $\chi_A'(h)\in C\times C\subset D[-\infty,\bar q]\times D[-\infty,\bar q]$. For $t_n\to0$ and $h_n\to h$ with $H+t_nh_n\in\mathbb D_\varphi\cap\mathcal U$,
  \[
    \gamma_n=\frac{\chi_A(H+t_nh_n)-\chi_A(H)}{t_n}=\Bigl(\frac{\rho_{H+t_nh_n}-\rho}{t_n},\,h_{1n}\Bigr)\in D[-\infty,\bar q]\times D[-\infty,\bar q],
  \]
  because $D[-\infty,\bar q]$ is linear, and, by (i),
  \[
    \|\gamma_n-\chi_A'(h)\|=\Bigl\|\frac{\rho_{H+t_nh_n}-\rho}{t_n}-\frac{\tau_1-\rho\tau_+}b\Bigr\|\vee\|h_{1n}-h_1\|\to0 .
  \]
\item \emph{Outer map.} By Lemma~\ref{lem:blocks}(ii) on $[-\infty,\bar q]$, with $M=1$, the map $\vartheta(A,B)=\int_{(-\infty,\cdot]}A\,dB$, from
  $D[-\infty,\bar q]\times BV_1[-\infty,\bar q]$ into $D[-\infty,\bar q]$, is Hadamard differentiable at the point $\chi_A(H)=(\rho,H_1)$,
  because $\int_{(-\infty,\bar q]}d|\rho|\le\log(1/d)<\infty$. It is differentiable in all directions of $D[-\infty,\bar q]\times D[-\infty,\bar q]$.
\item \emph{Conclusion.} Since $\chi_A(H+t_nh_n)=\chi_A(H)+t_n\gamma_n$,
  \[
    \frac{K_{H+t_nh_n}-K_H}{t_n}=\frac{\vartheta(\chi_A(H)+t_n\gamma_n)-\vartheta(\chi_A(H))}{t_n}\to\vartheta'_{(\rho,H_1)}(\chi_A'(h)),
  \]
  as in (v). So $G\mapsto K_G$ is Hadamard differentiable at $H$ into $D[-\infty,\bar q]$ tangentially to $\mathbb D_F$, with derivative
  \begin{gather*}
    \kappa=\int_{(-\infty,\cdot]}\frac{\tau_1-\rho\tau_+}b\,dH_1+\int_{(-\infty,\cdot]}\rho\,dh_1,\\
    \int_{(-\infty,t]}\rho\,dh_1=\rho(t)h_1(t)-\rho(-\infty)h_1(-\infty)-\int_{(-\infty,t]}h_{1-}\,d\rho .
  \end{gather*}
  (The boundary term $\rho(-\infty)h_1(-\infty)$ is $0$ for $h=\delta_x-H$ by \eqref{eq:pieces}; it is kept,
  because for $h\in\mathbb D_F$, $h_1(-\infty)=u_1(0)$ need not be $0$.)
\end{itemize}

\emph{Step (3): the cut.} By Lemma~\ref{lem:blocks}(i), $G\mapsto G_1/G_1(\infty)$ has derivative $h\mapsto g_1$ at $H$, in all directions. By (iii), with
$p=1-\xi$, $G\mapsto G^{-1}(1-\xi)$ is Hadamard differentiable at $F_1$ tangentially to $\mathcal C_q$, because $f_1(q)>0$ (A3). For $h\in\mathbb D_F$, $g_1$ is
continuous, since $h_1$ and $F_1$ are. So by (v), $q(\cdot)$ is Hadamard differentiable at $H$ tangentially to $\mathbb D_F$, with derivative
$\dot q=-g_1(q)/f_1(q)$. Hence $\chi(G)=(K_G,q(G))$ is Hadamard differentiable at $H$ into $D[-\infty,\bar q]\times\mathbb R$ tangentially to $\mathbb D_F$,
with derivative $(\kappa,\dot q)$; and $q(H+t_nh_n)\to q<\bar q$, so $q(H+t_nh_n)\in[-\infty,\bar q]$ for large $n$.

\emph{Step (4): the evaluation.} The real function $t\mapsto K_H(t)$ is differentiable at $q$ with derivative $\pi\rho(q)f_1(q)$: since
$dH_1=\pi\,dF_1$, for $\epsilon\downarrow0$,
\begin{gather*}
  \frac{K_H(q+\epsilon)-K_H(q)}\epsilon=\pi\rho(q)\frac{F_1(q+\epsilon)-F_1(q)}\epsilon+R_\epsilon,\\
  |R_\epsilon|\le\pi\sup_{(q,q+\epsilon]}|\rho-\rho(q)|\,\frac{F_1(q+\epsilon)-F_1(q)}\epsilon\to0,
\end{gather*}
because $\rho$ is continuous at $q$, and similarly for $\epsilon\uparrow0$; this is where (A3) enters. So by Lemma~\ref{lem:blocks}(iv), with $t_0=q$, an
interior point of $[-\infty,\bar q]$, $(G,t)\mapsto G(t)$ is Hadamard differentiable at $(K_H,q)$ tangentially to $\mathcal C_q\times\mathbb R$, with derivative
$(\kappa,\dot q)\mapsto\kappa(q)+\pi\rho(q)f_1(q)\dot q$. For $h\in\mathbb D_F$, $\kappa\in\mathcal C_q$: $\kappa$ is cadlag, and by the by-parts form
$\kappa(t)-\kappa(t-)=\{(\tau_1-\rho\tau_+)/b\}(t)\{H_1(t)-H_1(t-)\}+\rho(t)\{h_1(t)-h_1(t-)\}=0$, as $H_1$ and $h_1$ are continuous. So by (v),
$G\mapsto K_G(q(G))$ is Hadamard differentiable at $H$ tangentially to $\mathbb D_F$, with derivative $\kappa(q)-\pi\rho(q)g_1(q)$; the density $f_1(q)$ cancels.

\emph{Step (5).} The map $(x,c)\mapsto x/c$ is differentiable on $\mathbb R^2$ at $(\pi\AP_\xi,\pi)$, with derivative $(x',c')\mapsto x'/\pi-\AP_\xi c'/\pi$, and
$G\mapsto G_1(\infty)$ is linear, with derivative $h\mapsto h_1(\infty)$.

\emph{Derivative.} By (v) and $K_H(q)=\pi\AP_\xi$ \eqref{eq:EdH},
\[
  \varphi'_\xi(h)=\frac1\pi\Bigl\{\kappa(q)-\pi\rho(q)g_1(q)-\AP_\xi h_1(\infty)\Bigr\},
\]
which is \eqref{eq:deriv-old} with \eqref{eq:byparts}, because $h_{1-}=h_1$ for $h\in\mathbb D_F$. It is linear in $h$, and continuous on $\mathbb D_F$ by the bound of
Step~2 (Section~\ref{sec:steps12}).
\end{proof}

\subsection{The gap, in formulas}\label{sec:gap}

The influence function of Theorem~\ref{thm:ap-eps} is obtained by putting $h=\delta_x-H$ in \eqref{eq:deriv-old}. But \eqref{eq:deriv-old} is the
derivative only for $h\in\mathbb D_F$, and $\delta_x-H\notin\mathbb D_F$ (Section~\ref{sec:spaces}). So two things must be shown:
\begin{enumerate}[label=(\roman*),nosep]
\item a formula $\Lambda_\xi$ that is defined and continuous on all of $D$ and agrees with \eqref{eq:deriv-old} on $\mathbb D_F$ (Steps~1--2,
  Section~\ref{sec:steps12});
\item its value at $\delta_x-H$ (Step~3, Section~\ref{sec:step3});
\end{enumerate}
and then a lemma, proved from the first part of a textbook theorem, that turns (i) and (ii) into asymptotic linearity (Section~\ref{sec:concl}).

\subsection{Steps 1 and 2: a formula defined, and bounded, on all of $D$}\label{sec:steps12}

\paragraph{Step 1.} Substitute \eqref{eq:byparts} into \eqref{eq:deriv-old}. For every $h\in D$ define the number $\Lambda_\xi h$ by
\begin{equation}\label{eq:Lambda}
\begin{split}
  \pi\Lambda_\xi h={}&\underbrace{\int_{(-\infty,q]}\frac{\tau_1-\rho\tau_+}{b}\,dH_1}_{\rm (I)}
  +\underbrace{\rho(q)h_1(q)-\rho(-\infty)h_1(-\infty)-\int_{(-\infty,q]}h_1\,d\rho}_{\rm (II)}\\
  &\underbrace{-\pi\rho(q)g_1(q)}_{\rm (III)}\ \underbrace{-\AP_\xi h_1(\infty)}_{\rm (IV)} .
\end{split}
\end{equation}
In each term, $h$ enters either as the integrand of an integral against a fixed finite measure ($dH_1/b$ in (I), $d\rho$ in (II)), or
through a value of $h$ at a fixed point ($q$, $-\infty$, $\infty$). It never enters as the integrator. So $\Lambda_\xi h$ is defined for every
$h\in D$, and $h\mapsto\Lambda_\xi h$ is linear. For $h\in\mathbb D_F$ it is \eqref{eq:deriv-old} with \eqref{eq:byparts}: $\Lambda_\xi h=\varphi'_\xi(h)$.

\paragraph{Step 2.} \emph{For every $h\in D$, $|\Lambda_\xi h|\le C_\xi\|h\|$, where $C_\xi=\pi^{-1}\{6/\xi+5+\log(1/(\pi\xi))\}$.}
Term by term, with \eqref{eq:elem} and Lemma~\ref{lem:rho}:
\begin{center}
\begin{tabular}{@{}lll@{}}
\toprule
Term & Bound & Reason\\\midrule
(I) & $6\|h\|/\xi$ & $|\tau_1-\rho\tau_+|\le6\|h\|$; $b\ge\pi\xi$ on $(-\infty,q]$; $H_1(q)\le\pi$\\
first two parts of (II) & $2\|h\|$ & $0\le\rho\le1$\\
$\int h_1\,d\rho$ in (II) & $\log\{1/(\pi\xi)\}\|h\|$ & $\int_{(-\infty,q]}d|\rho|\le\log\{1/(\pi\xi)\}$\\
(III) & $2\|h\|$ & $\pi|g_1(q)|\le2\|h\|$; $\rho\le1$\\
(IV) & $\|h\|$ & $0\le\AP_\xi\le1$\\
\bottomrule
\end{tabular}
\end{center}
Adding and dividing by $\pi$ gives the bound. A linear map with such a bound is continuous: $|\Lambda_\xi h_n-\Lambda_\xi h|\le C_\xi\|h_n-h\|$.
So $\Lambda_\xi$ is a continuous linear map on all of $D$ that agrees with $\varphi'_\xi$ on $\mathbb D_F$. This is (i) of Section~\ref{sec:gap}.

\subsection{Step 3: the value on the one-observation direction}\label{sec:step3}

\begin{lemma}[Integration by parts for $\rho$ and $H_1$]\label{lem:ibp}
$\displaystyle\int_{(-\infty,q]}\rho\,dH_1=\rho(q)H_1(q)-\int_{(-\infty,q]}H_1\,d\rho$.
\end{lemma}
\begin{proof}
$H_1(t)=\int\1(u\le t)\,dH_1(u)$, since $H_1(-\infty)=0$. By Fubini's theorem for the finite measures $dH_1$ and $d\rho$,
\begin{align*}
  \int_{(-\infty,q]}H_1\,d\rho&=\iint\1(u\le t\le q)\,dH_1(u)\,d\rho(t)=\int_{(-\infty,q]}\{\rho(q)-\rho(u-)\}\,dH_1(u)\\
  &=\rho(q)H_1(q)-\int_{(-\infty,q]}\rho\,dH_1,
\end{align*}
since $\int\1(u\le t\le q)\,d\rho(t)=\rho(q)-\rho(u-)$, and $\rho(u-)=\rho(u)$ by continuity (Lemma~\ref{lem:rho}(b)).
\end{proof}

Let $(S',Z')$ be a pair with the distribution of $(S,Z)$, used only as a variable of integration, and define, for $x=(s,z)$,
\[
  h_\xi(s,z)=E\Bigl\{Z'\1(S'<s,\ S'\le q)\frac{z-\rho(S')}{b(S')}\Bigr\}=\int_{(-\infty,q]}\1(t<s)\frac{z-\rho(t)}{b(t)}\,dH_1(t)
\]
(the second form by \eqref{eq:EdH}). This is the notation of Theorem~\ref{thm:ap-eps}; $h_\xi$ is a number for each $(s,z)$, not a direction.

\begin{proposition}\label{prop:psi}
For $x=(s,z)$, $\Lambda_\xi(\delta_x-H)=\psi_\xi(s,z)$, where
\[
  \pi\psi_\xi(s,z)=z\bigl\{(\rho(s)-\rho(q))\1(s\le q)+\rho(q)(1-\xi)-\AP_\xi\bigr\}+h_\xi(s,z).
\]
So $\psi_\xi$ is the influence function of Theorem~\ref{thm:ap-eps}.
\end{proposition}
\begin{proof}
Put $h=\delta_x-H$ in \eqref{eq:Lambda} and use its pieces \eqref{eq:pieces}.

(I) By \eqref{eq:pieces}, $\tau_1-\rho\tau_+=\{z-\rho(t)\}\1(t<s)$, so (I) $=h_\xi(s,z)$.

(II) Here $h_1(t)=z\1(s\le t)-H_1(t)$ and $h_1(-\infty)=0$. Since $d\rho$ has no atoms,
$\int_{(-\infty,q]}z\1(s\le t)\,d\rho(t)=z\{\rho(q)-\rho(s)\}\1(s\le q)$. Hence
\begin{align*}
  \text{(II)}&=\rho(q)\{z\1(s\le q)-H_1(q)\}-z\{\rho(q)-\rho(s)\}\1(s\le q)+\int_{(-\infty,q]}H_1\,d\rho\\
  &=z\rho(s)\1(s\le q)-\Bigl\{\rho(q)H_1(q)-\int_{(-\infty,q]}H_1\,d\rho\Bigr\}\\
  &=z\rho(s)\1(s\le q)-\int_{(-\infty,q]}\rho\,dH_1=z\rho(s)\1(s\le q)-\pi\AP_\xi,
\end{align*}
by Lemma~\ref{lem:ibp} and \eqref{eq:EdH}.

(III) By \eqref{eq:pieces} and $F_1(q)=1-\xi$: (III) $=-\pi\rho(q)\cdot z\{\1(s\le q)-(1-\xi)\}/\pi=-\rho(q)z\{\1(s\le q)-(1-\xi)\}$.

(IV) By \eqref{eq:pieces}: (IV) $=-\AP_\xi(z-\pi)$.

Adding: $z\rho(s)\1(s\le q)-\pi\AP_\xi-z\rho(q)\1(s\le q)+z\rho(q)(1-\xi)-z\AP_\xi+\pi\AP_\xi+h_\xi(s,z)$, which is $\pi\psi_\xi(s,z)$.
\end{proof}

\subsection{Conclusion: asymptotic linearity and the variance}\label{sec:concl}

\subsubsection*{Probability notions used}
\begin{itemize}[nosep]
\item $Y_n=o_P(1)$: $P(|Y_n|>\epsilon)\to0$ for every $\epsilon>0$ (with outer probability if $Y_n$ is not measurable).
\item $\ell^\infty(\Rbar)^2$: the pairs of bounded functions on $\Rbar$, with the sup norm; it contains $D$.
\item $Y_n\rightsquigarrow Y$ (\emph{weak convergence}) in a normed space: $E^*f(Y_n)\to Ef(Y)$ for every bounded continuous real $f$ on the space
  ($E^*$: outer expectation). For real $Y_n$ this is convergence in distribution.
\item For a set $T$, $\ell^\infty(T)$ is the space of bounded real functions on $T$ with the sup norm; $\ell^\infty(\Rbar)^2$ above is the case of pairs.
\item A Borel measurable random element $Y$ of a normed space is \emph{tight} if for every $\epsilon>0$ there is a compact set $K$ with $P(Y\in K)\ge1-\epsilon$.
  $Y$ is \emph{separable} if $P(Y\in S)=1$ for some separable measurable set $S$ (one with a countable dense subset).
  \emph{Tight implies separable} (van der Vaart and Wellner (1996), Section~1.3): choose compact $K_m$ with $P(Y\in K_m)\ge1-1/m$; then $P(Y\in\bigcup_mK_m)=1$. A compact set
  $K$ in a metric space is separable (for each $r=1,2,\dots$, finitely many balls of radius $1/r$ cover $K$; their centres, over all $r$, form a
  countable dense subset), and a countable union of separable sets is separable. So $S=\bigcup_mK_m$ works.
  If $Y$ is tight and $A$ is a continuous map, $A(Y)$ is tight (images of compact sets are compact).
\item A \emph{Gaussian process} $(Y(t))_{t\in T}$: every finite set of its values is jointly normal. \emph{Centred}: $EY(t)=0$.
\item An estimator $\widehat M$ of $M$ is \emph{asymptotically linear with influence function} $\psi$ if $E\psi(X)=0$, $E\psi(X)^2<\infty$ and
  $\sqrt n(\widehat M-M)=n^{-1/2}\sum_i\psi(X_i)+o_P(1)$. Then, by the central limit theorem,
  $\sqrt n(\widehat M-M)\rightsquigarrow N(0,E\psi(X)^2)$.
\end{itemize}

\subsubsection*{Two facts used as inputs}

\begin{fact}[Empirical process]\label{fact:A}
Under (A1)--(A2), $\sqrt n(\widehat H-H)\rightsquigarrow\mathbb G_H$ in $\ell^\infty(\Rbar)^2$, where $\mathbb G_H$ is tight and, with probability one, has its paths in $\mathbb D_F$.
\end{fact}
\begin{proof}
\emph{Step A1 (Donsker).} For $(t,z)\in\Rbar^2$ let
\[
  \mathbb F_n(t,z)=\frac1n\sum_{i=1}^n\1(S_i\le t,\ Z_i\le z),\qquad F_X(t,z)=P(S\le t,\ Z\le z),
\]
the empirical and true distribution functions of $X=(S,Z)\in\mathbb R^2$. Here $\1(S\le t,Z\le z)=\1\{X\in(-\infty,t]\times(-\infty,z]\}$, a lower
rectangle; for $t=-\infty$ it is $0$, for $t=+\infty$ it is $\1(Z\le z)$. By van der Vaart and Wellner (1996), Example~2.1.3, the class
$\{\1_{(-\infty,\mathbf t]}:\mathbf t\in\Rbar^2\}$ is $P$-Donsker: $\sqrt n(\mathbb F_n-F_X)\rightsquigarrow\mathbb G$ in $\ell^\infty(\Rbar^2)$, where $\mathbb G$ is tight and Borel measurable.
(VW index the process by the functions $\1_{(-\infty,\mathbf t]}$; indexing by $\mathbf t$ instead is the map $y\mapsto\{\mathbf t\mapsto y(\1_{(-\infty,\mathbf t]})\}$, which is
linear and preserves the sup norm, so the continuous mapping theorem transfers the statement.) By van der Vaart and Wellner (1996), Section~2.1, (2.1.2), $\mathbb G$ is a zero-mean
Gaussian process (the $P$-Brownian bridge); with $f_{\mathbf t}=\1_{(-\infty,\mathbf t]}$ and $\mathbb G(\mathbf t)=\mathbb Gf_{\mathbf t}$,
\[
  \mathrm{Cov}\{\mathbb G(\mathbf s),\mathbb G(\mathbf t)\}=E\,\mathbb G(\mathbf s)\mathbb G(\mathbf t)=Pf_{\mathbf s}f_{\mathbf t}-Pf_{\mathbf s}\,Pf_{\mathbf t}=\mathrm{Cov}\{\1(X\le\mathbf s),\1(X\le\mathbf t)\}.
\]

\emph{Step A2 ($H$ is a linear image; tightness).} For $g\in\ell^\infty(\Rbar^2)$ and $t\in\Rbar$ define
\[
  (Ag)(t)=\bigl(g(t,1)-g(t,0),\ g(t,0)\bigr).
\]
Since $Z\in\{0,1\}$, $\1(S\le t,Z\le1)-\1(S\le t,Z\le0)=\1(S\le t,Z=1)$ and $\1(S\le t,Z\le0)=\1(S\le t,Z=0)$; so $A\mathbb F_n=\widehat H$ and $AF_X=H$.
\begin{enumerate}[label=(\alph*),nosep]
\item \emph{$A$ is continuous.} $A$ is linear, and for every $t\in\Rbar$, $|(Ag)_1(t)|=|g(t,1)-g(t,0)|\le2\sup|g|$ and $|(Ag)_0(t)|=|g(t,0)|\le\sup|g|$;
  so $\|Ag\|\le2\sup|g|$. Applied to $g-g'$: $\|Ag-Ag'\|=\|A(g-g')\|\le2\sup|g-g'|$. So $A$ is Lipschitz, hence continuous.
\item \emph{Weak convergence.} By the continuous mapping theorem ($X_n\rightsquigarrow X$ and $A$ continuous imply $A(X_n)\rightsquigarrow A(X)$), with
  $X_n=\sqrt n(\mathbb F_n-F_X)$, $X=\mathbb G$ and linearity of $A$:
  $\sqrt n(\widehat H-H)=\sqrt n(A\mathbb F_n-AF_X)=A\{\sqrt n(\mathbb F_n-F_X)\}\rightsquigarrow\mathbb G_H:=A\mathbb G$.
\item \emph{$\mathbb G_H$ is Borel measurable:} $A$ is continuous, hence Borel measurable, and $\mathbb G$ is Borel measurable (Step A1); so is $A\circ\mathbb G$.
\item \emph{$A$ maps compact sets to compact sets.} Let $K\subset\ell^\infty(\Rbar^2)$ be compact and $Ag_n\in A(K)$ with $g_n\in K$. A subsequence
  $g_{n'}\to g\in K$; by continuity, $Ag_{n'}\to Ag\in A(K)$. So $A(K)$ is compact; in particular closed, hence Borel.
\item \emph{$\mathbb G_H$ is tight.} Let $\epsilon>0$. As $\mathbb G$ is tight, there is a compact $K$ with $P(\mathbb G\in K)\ge1-\epsilon$. If $\mathbb G\in K$ then $A\mathbb G\in A(K)$, so
  $P(\mathbb G_H\in A(K))\ge P(\mathbb G\in K)\ge1-\epsilon$, with $A(K)$ compact by (d).
\end{enumerate}

\emph{Step A3 (paths in $\mathbb D_F$).} Let $\rho_P(\mathbf s,\mathbf t)=\mathrm{sd}\{\1(X\le\mathbf s)-\1(X\le\mathbf t)\}$ for $\mathbf s,\mathbf t\in\Rbar^2$. Since $\sqrt n(\mathbb F_n-F_X)$
converges weakly to a tight limit (Step A1), conditions (i) and (ii) of van der Vaart (1998), Theorem~18.14, hold. By Lemma~18.15 there,
there is a semimetric $\rho$ on $\Rbar^2$ for which $\Rbar^2$ is totally bounded and such that the weak limit $\mathbb G$ can be constructed to have
almost all sample paths in $UC(\Rbar^2,\rho)$, the functions uniformly continuous with respect to $\rho$; since $\mathbb G$ is zero-mean Gaussian
(Step A1), $\rho$ can be taken as $\rho(\mathbf s,\mathbf t)=\mathrm{sd}\{\mathbb G(\mathbf s)-\mathbb G(\mathbf t)\}$. By the covariance in Step A1,
$\mathrm{Var}\{\mathbb G(\mathbf s)-\mathbb G(\mathbf t)\}=E\mathbb G(\mathbf s)^2-2E\mathbb G(\mathbf s)\mathbb G(\mathbf t)+E\mathbb G(\mathbf t)^2=\mathrm{Var}\{\1(X\le\mathbf s)-\1(X\le\mathbf t)\}$, so $\rho=\rho_P$. We use this construction of $\mathbb G$; it has the
same law, so Steps A1--A2 are unchanged. (Total boundedness is part of the lemma's conclusion and needs no check here; it concerns the
semimetric space $(\Rbar^2,\rho_P)$, in which distinct points with equal $F$-values may be at distance $0$.) Fix an outcome in the
probability-one event where the path is in $UC(\Rbar^2,\rho_P)$.

\emph{The inverse $F^{-1}$.} For $v\in[0,1]$ let $F^{-1}(v)=\inf\{t\in\Rbar:F(t)\ge v\}$ (so $F^{-1}(0)=-\infty$). Under (A2),
\begin{equation}\label{eq:FFinv}
  F(F^{-1}(v))=v,\qquad v\in[0,1].
\end{equation}
Write $t_v=F^{-1}(v)$. First, $F(t_v)\ge v$: $F(t)\ge v$ for $t\downarrow t_v$, and $F$ is right-continuous. Second, $F(t_v)\le v$: every $t<t_v$ has $F(t)<v$, and $F$ is
continuous by (A2), so letting $t\uparrow t_v$ gives $F(t_v)\le v$ (if $t_v=-\infty$, then $F(t_v)=0=v$). Without (A2), a jump of $F$ would skip some
values $v$, and then $F(F^{-1}(v))>v$.
\begin{enumerate}[label=(\arabic*),nosep]
\item \emph{$\rho_P$ measures distance by probability mass.} For fixed $z\in\{0,1\}$ and $t,t'\in\Rbar$, the difference $\1(S\le t,Z\le z)-\1(S\le t',Z\le z)$
  takes values in $\{-1,0,1\}$ and is nonzero only if $Z\le z$ and $S$ lies between $t$ and $t'$. Its square equals its absolute value, so
  \[
    \rho_P\{(t,z),(t',z)\}^2\le E\{\1(S\le t,Z\le z)-\1(S\le t',Z\le z)\}^2\le|F(t)-F(t')| ,
  \]
  since the expectation is at most $P(t\wedge t'<S\le t\vee t')=|F(t)-F(t')|$.
\item \emph{Small $F$-distance, small path differences.} Let $\epsilon>0$. Uniform $\rho_P$-continuity gives $\delta>0$ with $|\mathbb G(\mathbf s)-\mathbb G(\mathbf t)|<\epsilon$ whenever
  $\rho_P(\mathbf s,\mathbf t)<\delta$. If $|F(t)-F(t')|<\delta^2$, then by (1) $\rho_P\{(t,z),(t',z)\}<\delta$ for $z=0$ and $z=1$, so, with $\mathbb G_{H,1}(t)=\mathbb G(t,1)-\mathbb G(t,0)$ and
  $\mathbb G_{H,0}(t)=\mathbb G(t,0)$,
  \begin{equation}\label{eq:star}
    |\mathbb G_{H,j}(t)-\mathbb G_{H,j}(t')|<2\epsilon,\qquad j=0,1 .
  \end{equation}
\item \emph{The path depends on $t$ only through $F(t)$.} Define, for $v\in[0,1]$,
  \[
    u_j(v):=\mathbb G_{H,j}(F^{-1}(v)) .
  \]
  Fix $t\in\Rbar$ and put $t'=F^{-1}(F(t))$. By \eqref{eq:FFinv}, $F(t')=F(t)$, so $|F(t)-F(t')|=0<\delta^2$ for every $\epsilon$, and \eqref{eq:star} gives
  $\mathbb G_{H,j}(t)=\mathbb G_{H,j}(t')$:
  \[
    \mathbb G_{H,j}(t)=\mathbb G_{H,j}\bigl(F^{-1}(F(t))\bigr)=u_j(F(t)).
  \]
  ($t'$ can differ from $t$: when $F$ is flat on $[t',t]$, i.e.\ $S$ has no mass there; then the path takes the same value at $t'$ and $t$, as $\widehat H$ does.)
\item \emph{$u_j$ is continuous.} If $|v-v'|<\delta^2$, then by \eqref{eq:FFinv} $|F(F^{-1}(v))-F(F^{-1}(v'))|=|v-v'|<\delta^2$, and \eqref{eq:star} at the points
  $F^{-1}(v)$, $F^{-1}(v')$ gives $|u_j(v)-u_j(v')|<2\epsilon$. So $u_j\in C[0,1]$, and $\mathbb G_H=(u_1\circ F,u_0\circ F)\in\mathbb D_F$.
\end{enumerate}
On the null set where the paths of $\mathbb G$ are not uniformly $\rho_P$-continuous, set $\mathbb G_H=0$; this changes neither its law nor tightness.
\end{proof}
\noindent\emph{Not needed:} the covariance formula of $\mathbb G_H$ (it is stated after Definition~\ref{def:H} but not used in the proofs; the covariance of
$\mathbb G$ is used only to identify $\rho$ with $\rho_P$ in Step A3), a separate separability argument
(tightness gives it), and weak convergence in $D$ itself (the ambient space below is $\ell^\infty(\Rbar)^2$, which contains $D$).

\begin{fact}[Functional delta method; van der Vaart 1998, Theorem~20.8, first part]\label{fact:B}
Let $\phi:\mathbb D_\phi\subset\mathbb D\to\mathbb R$ be Hadamard differentiable at $\theta$ tangentially to $\mathbb D_0$. Let $T_n$ be random elements of $\mathbb D_\phi$ and $r_n\to\infty$
numbers with $r_n(T_n-\theta)\rightsquigarrow T$, where $T$ is tight (hence separable) and takes its values in $\mathbb D_0$. Then $r_n\{\phi(T_n)-\phi(\theta)\}\rightsquigarrow\phi'_\theta(T)$.
\end{fact}
Only this first part of Theorem~20.8 is used. Its second part is replaced by the following lemma, proved from the first part.

\begin{lemma}[Linear approximation from a continuous extension]\label{lem:lin}
In the setting of Fact~\ref{fact:B}, let $\mathbb L\subset\mathbb D$ be a linear subspace that contains $\mathbb D_0$ and every $G-\theta$ with $G\in\mathbb D_\phi$. Let
$L:\mathbb L\to\mathbb R$ be linear, with $|Lh|\le C\|h\|$ for all $h\in\mathbb L$ and some constant $C$, and with $Lh=\phi'_\theta(h)$ for $h\in\mathbb D_0$. Then
\[
  r_n\{\phi(T_n)-\phi(\theta)\}=L\{r_n(T_n-\theta)\}+o_P(1).
\]
\end{lemma}
\begin{proof}
Define $\chi(G)=\phi(G)-L(G-\theta)$ for $G\in\mathbb D_\phi$; so $\chi(\theta)=\phi(\theta)$. Let $t_n\to0$ ($t_n\ne0$), $\|h_n-h\|\to0$, $h\in\mathbb D_0$,
$\theta+t_nh_n\in\mathbb D_\phi$; then $h_n=\{(\theta+t_nh_n)-\theta\}/t_n\in\mathbb L$. Since $L(t_nh_n)=t_nL(h_n)$,
\[
  \frac{\chi(\theta+t_nh_n)-\chi(\theta)}{t_n}=\frac{\phi(\theta+t_nh_n)-\phi(\theta)}{t_n}-L(h_n).
\]
The first term tends to $\phi'_\theta(h)=Lh$ (the definition of Hadamard differentiability; only the limit $h$ is in $\mathbb D_0$). The
second tends to $Lh$, because $|L(h_n)-Lh|=|L(h_n-h)|\le C\|h_n-h\|\to0$; here $h_n$ need not be in $\mathbb D_0$, and this is the only place where
$L$ is used off $\mathbb D_0$. So $\chi$ is Hadamard differentiable at $\theta$ tangentially to $\mathbb D_0$ with derivative $\chi'_\theta=0$. Fact~\ref{fact:B}
applied to $\chi$ gives
\[
  r_n\{\chi(T_n)-\chi(\theta)\}=r_n\{\phi(T_n)-\phi(\theta)\}-L\{r_n(T_n-\theta)\}\rightsquigarrow0 ,
\]
and weak convergence of real random variables to the constant $0$ means $P^*(|\cdot|>\epsilon)\to0$ for every $\epsilon>0$, that is, $o_P(1)$.
\end{proof}
\noindent\emph{Comments.} (a) The lemma needs $L$ continuous on all of $\mathbb L$; it does not need $\phi$ to be Hadamard differentiable tangentially to
all of $\mathbb D$ (for $\varphi_\xi$ that would fail: the quantile $q$ is not differentiable in directions with a jump at $q$).
(b) The extension $L$ need not be unique, and the influence function does not depend on the choice. If $L_1$, $L_2$ are two such extensions
and $r_n(T_n-\theta)=n^{-1/2}\sum_i(\delta_{X_i}-H)$ as in \eqref{eq:avg}, the lemma gives $n^{-1/2}\sum_i(L_1-L_2)(\delta_{X_i}-H)=o_P(1)$. The terms
$(L_1-L_2)(\delta_{X_i}-H)$ are independent, bounded, with the same distribution, and mean $(L_1-L_2)(E\delta_X-H)=0$ (as in the proof of
Proposition~\ref{prop:main}); by the central limit theorem the sum tends to $N(0,v)$ with $v=E\{(L_1-L_2)(\delta_X-H)\}^2$. So $v=0$, and
$L_1(\delta_X-H)=L_2(\delta_X-H)$ with probability one.

\subsubsection*{The result}

\begin{proposition}\label{prop:main}
Under (A1), (A2), (A3), $\varphi_\xi(\widehat H)$, and hence $\widehat\AP_\xi$, is asymptotically linear with influence function $\psi_\xi$:
\[
  \sqrt n\{\varphi_\xi(\widehat H)-\AP_\xi\}=\frac1{\sqrt n}\sum_{i=1}^n\psi_\xi(S_i,Z_i)+o_P(1),
\]
with $|\psi_\xi|\le C_\xi$ and $E\psi_\xi(S,Z)=0$. Hence $\sqrt n(\widehat\AP_\xi-\AP_\xi)\rightsquigarrow N(0,\sigma_\xi^2)$ with $\sigma_\xi^2=E\psi_\xi(S,Z)^2$.
\end{proposition}
\begin{proof}
Apply Lemma~\ref{lem:lin} with $\mathbb D=\ell^\infty(\Rbar)^2$, $\mathbb L=D$, $\phi=\varphi_\xi$, $\mathbb D_\phi=\mathbb D_\varphi$, $\theta=H$, $\mathbb D_0=\mathbb D_F$, $T_n=\widehat H$, $r_n=\sqrt n$, $L=\Lambda_\xi$. Its conditions:
\begin{itemize}[nosep]
\item Hadamard differentiability at $H$ tangentially to $\mathbb D_F$: Proposition~\ref{prop:hadamard}.
\item $\sqrt n(\widehat H-H)\rightsquigarrow\mathbb G_H$ in $\ell^\infty(\Rbar)^2$, with $\mathbb G_H$ tight and with values in $\mathbb D_F$: Fact~\ref{fact:A}.
\item $\mathbb L=D$ contains $\mathbb D_F$ (Section~\ref{sec:spaces}) and every $G-H$ with $G\in\mathbb D_\varphi\subset D$.
\item $\Lambda_\xi$ is linear on all of $D$ with $|\Lambda_\xi h|\le C_\xi\|h\|$ (Steps~1--2), and $\Lambda_\xi h=\varphi'_\xi(h)$ for $h\in\mathbb D_F$ (Step~1).
\end{itemize}
So $\sqrt n\{\varphi_\xi(\widehat H)-\varphi_\xi(H)\}=\Lambda_\xi\{\sqrt n(\widehat H-H)\}+o_P(1)$. By \eqref{eq:avg} and linearity of $\Lambda_\xi$,
$\Lambda_\xi\{\sqrt n(\widehat H-H)\}=n^{-1/2}\sum_i\Lambda_\xi(\delta_{X_i}-H)=n^{-1/2}\sum_i\psi_\xi(X_i)$, by Proposition~\ref{prop:psi}.

Bounded: $|\psi_\xi(x)|\le C_\xi\|\delta_x-H\|\le C_\xi$ (Step~2). Mean zero: each term of \eqref{eq:Lambda} is an integral of $h$ against a finite
measure or a value of $h$ at a point, so by Fubini's theorem $E\Lambda_\xi(\delta_X-H)=\Lambda_\xi(E\delta_X-H)$, where $E\delta_X$ is the pair
$t\mapsto(E\{Z\1(S\le t)\},E\{(1-Z)\1(S\le t)\})=H(t)$; so $E\psi_\xi(X)=\Lambda_\xi(0)=0$. The central limit theorem gives the normal limit.
Finally $\sqrt n\{\widehat\AP_\xi-\varphi_\xi(\widehat H)\}\to0$ in probability (Lemma~\ref{lem:plugin}).
\end{proof}
\section{Consistency of the plug-in standard error}\label{sec:sigma}

This appendix proves that the standard error of Algorithm~\ref{alg:ap} is consistent. It uses Definition~\ref{def:u} and Lemma~\ref{lem:h}
of Appendix~\ref{sec:ap-eps} and Lemma~\ref{lem:plugin} of Appendix~\ref{app:Dprime}.

Sort the sample by decreasing score and index it $k=1,\dots,n$ from the top. Under (A2) there are no ties with probability one,
and Algorithm~\ref{alg:ap} computes, with $\widehat\pi=n_1/n$,
\[
  \widehat b_k=\frac kn,\qquad \widehat\rho_k=\frac{Z_1+\dots+Z_k}k,\qquad
  \widehat h_k=\frac1n\sum_{j=k}^n Z_j\frac{Z_k-\widehat\rho_j}{\widehat b_j},\qquad
  \widehat\psi_k=\frac{Z_k(\widehat\rho_k-\widehat\AP)+\widehat h_k}{\widehat\pi},
\]
and $\widehat\sigma=\mathrm{sd}(\widehat\psi_1,\dots,\widehat\psi_n)$. In terms of the sample $(S_i,Z_i)$: $\widehat b_k=P_n\1(S\ge S_{(k)})$, $\widehat\rho_k=\widehat\rho(S_{(k)})$
counts $S\ge S_{(k)}$, and $\widehat h_k$ is the plug-in version of
$h(s,z)=E\{Z'\1(S'<s)(z-\rho(S'))/b(S')\}$ of Theorem~\ref{thm:auprc} at $(s,z)=(S_{(k)},Z_k)$, the sum running over the cases scored
at or below $S_{(k)}$.

\begin{proposition}[Consistency of $\widehat\sigma$]\label{prop:sigma}
Under (A1)--(A2), $\widehat\sigma\to\sigma$ in probability, where $\sigma^2=E\psi(S,Z)^2$ is the asymptotic variance of Theorem~\ref{thm:auprc}.
\end{proposition}

\begin{proof}
Write $\psi_k=\psi(S_{(k)},Z_k)$, $N_k=\pi\psi_k=Z_k\{\rho(S_{(k)})-\AP\}+h(S_{(k)},Z_k)$ and $\widehat N_k=\widehat\pi\widehat\psi_k$; $P_n$ averages over $k$.

\emph{Step 0 (reduction).} Since $E\psi^2<\infty$ (Lemma~\ref{lem:h}(i)), the strong law gives $P_n\psi\to E\psi=0$ and $P_n\psi^2\to\sigma^2$ almost surely. By
Minkowski's inequality, $|(P_n\widehat\psi^2)^{1/2}-(P_n\psi^2)^{1/2}|\le\{P_n(\widehat\psi-\psi)^2\}^{1/2}$ and $|P_n\widehat\psi-P_n\psi|\le\{P_n(\widehat\psi-\psi)^2\}^{1/2}$, and the
factor $n/(n-1)$ in the sample standard deviation tends to $1$. Since $\widehat\psi-\psi=(\widehat N-N)/\widehat\pi+N(1/\widehat\pi-1/\pi)$, $\widehat\pi\to\pi>0$ and
$P_nN^2\to\pi^2\sigma^2$, it suffices to show that
\[
  X_n=P_n(\widehat N-N)^2\to0\quad\text{in probability.}
\]

\emph{Step 1 (notation).} Fix $\delta\in(0,1)$ and put $w(t)=\1\{b(t)\ge\delta\}$, so that $w+(1-w)=1$. Split $h$ and $\widehat h_k$ by $w$ at the score that is
summed over:
\begin{align*}
  h^B(s,z)&=E\Bigl\{Z'\1(S'<s)\,w(S')\frac{z-\rho(S')}{b(S')}\Bigr\},\\
  h^T(s,z)&=E\Bigl\{Z'\1(S'<s)\,\{1-w(S')\}\frac{z-\rho(S')}{b(S')}\Bigr\},\\
  \widehat h^B_k&=\frac1n\sum_{j=k}^nw(S_{(j)})Z_j\frac{Z_k-\widehat\rho_j}{\widehat b_j},\\
  \widehat h^T_k&=\frac1n\sum_{j=k}^n\{1-w(S_{(j)})\}Z_j\frac{Z_k-\widehat\rho_j}{\widehat b_j},
\end{align*}
so that $h=h^B+h^T$ and $\widehat h_k=\widehat h^B_k+\widehat h^T_k$. Let $\widehat A(s)=P_n\{Z\1(S\ge s)\}$, $\widehat B(s)=P_n\1(S\ge s)$, $a(s)=P(Z=1,S\ge s)$, $b(s)=P(S\ge s)$ ($=P(S>s)$
under (A2)), and define the random quantities
\begin{align*}
  \Delta_n&=\sup_s|\widehat A(s)-a(s)|+\sup_s|\widehat B(s)-b(s)|,\\
  U_n&=\max_{z\in\{0,1\}}\sup_s\bigl|(P_n-P)\{Z'\1(S'\le s)g_z(S')\}\bigr|,\qquad g_z(t)=w(t)\frac{z-\rho(t)}{b(t)},\\
  m_n&=nP_n\1\{b(S)<\delta\},\qquad V_n=P_n\bigl[\log^2\{\delta/b(S)\}\1\{b(S)<\delta\}\bigr].
\end{align*}
Since $b$ is nonincreasing, the cases with $b(S_{(j)})<\delta$ are the top $m_n$.

\emph{Step 2 (an exact decomposition).} For every $k$ and every $\delta$,
\begin{align*}
  \widehat N_k-N_k={}&\underbrace{Z_k\{\widehat\rho_k-\rho(S_{(k)})\}w(S_{(k)})}_{D_{1k}}
  +\underbrace{Z_k\{\widehat\rho_k-\rho(S_{(k)})\}\{1-w(S_{(k)})\}}_{D_{2k}}
  \underbrace{-Z_k(\widehat\AP-\AP)}_{D_{3k}}\\
  &+\underbrace{\widehat h^B_k-h^B_k}_{D_{4k}}
  +\underbrace{\widehat h^T_k}_{D_{5k}}
  \underbrace{-h^T_k}_{D_{6k}} .
\end{align*}
The left side does not depend on $\delta$; the pieces do, and their sum does not. By $(\sum_{i=1}^6a_i)^2\le6\sum_{i=1}^6a_i^2$,
\[
  X_n\le6\sum_{i=1}^6T_i,\qquad T_i=P_nD_i^2 .
\]

\emph{Step 3 (each piece on a good event).} Let $G_n(\delta)$ be the event
\[
  \Delta_n\le\delta^4/20,\qquad U_n\le\delta/2,\qquad m_n/n\le2\delta,\qquad |\widehat\AP-\AP|\le\delta,\qquad V_n\le4\delta .
\]
On $G_n(\delta)$ we have $\Delta_n\le\delta/2$, so $\widehat B(t)\ge\delta/2$ wherever $b(t)\ge\delta$, and there
\[
  |\widehat\rho(t)-\rho(t)|\le\frac{|\widehat A-a|}{\widehat B}+a\Bigl|\frac1{\widehat B}-\frac1b\Bigr|\le\frac{2\Delta_n}\delta+\frac{2\Delta_n}{\delta^2}\le\frac{4\Delta_n}{\delta^2},\qquad
  \Bigl|\frac1{\widehat B(t)}-\frac1{b(t)}\Bigr|\le\frac{2\Delta_n}{\delta^2}.
\]
The six pieces are then bounded as follows; every bound is deterministic on $G_n(\delta)$.
\begin{center}\small
\begin{tabular}{@{}llp{7.2cm}@{}}
\toprule
piece & bound on $G_n(\delta)$ & reason\\\midrule
$T_1$ & $(4\Delta_n/\delta^2)^2\le\delta^4/25\le\delta$ & the bound on $|\widehat\rho-\rho|$ where $b\ge\delta$\\
$T_2$ & $m_n/n\le2\delta$ & $|D_{2k}|\le1$, and $D_{2k}\ne0$ only for the top $m_n$ cases\\
$T_3$ & $(\widehat\AP-\AP)^2\le\delta^2\le\delta$ & \\
$T_4$ & $(\max_k|D_{4k}|)^2\le\delta^2\le\delta$ & $\max_k|D_{4k}|\le8\Delta_n/\delta^3+2\Delta_n/\delta^2+U_n\le0.4\delta+0.1\delta^2+0.5\delta\le\delta$ (below)\\
$T_5$ & $5m_n/n\le10\delta$ & harmonic sums (below)\\
$T_6$ & $V_n\le4\delta$ & $|h^T(s,z)|\le\log\{\delta/b(s)\}\1\{b(s)<\delta\}$ (below)\\
\bottomrule
\end{tabular}
\end{center}
\begin{itemize}
\item \emph{$T_4$.} At $(s,z)=(S_{(k)},Z_k)$, and since $\1(S'\le s)$ and $\1(S'<s)$ have the same expectation under (A2),
  \[
    D_{4k}=P_n\Bigl[Z'\1(S'\le s)w(S')\Bigl\{\frac{z-\widehat\rho(S')}{\widehat B(S')}-\frac{z-\rho(S')}{b(S')}\Bigr\}\Bigr]+(P_n-P)\{Z'\1(S'\le s)g_z(S')\}.
  \]
  Where $w=1$, the brace is at most $|\widehat\rho-\rho|/\widehat B+|z-\rho|\,|1/\widehat B-1/b|\le8\Delta_n/\delta^3+2\Delta_n/\delta^2$; the second part is at most $U_n$.
\item \emph{$T_5$.} Each summand of $\widehat h^T_k$ is at most $1/(n\widehat b_j)=1/j$ in absolute value, and only $j\le m_n$ contribute. So $D_{5k}=0$ for $k>m_n$,
  and for $k\le m_n$, $|D_{5k}|\le\sum_{j=k}^{m_n}1/j\le1+\log(m_n/k)$, as in the proof of Lemma~\ref{lem:plugin}. Since $u\mapsto\{1+\log(1/u)\}^2$ is decreasing on
  $(0,1]$, $T_5\le n^{-1}\sum_{k=1}^{m_n}\{1+\log(m_n/k)\}^2\le(m_n/n)\int_0^1\{1+\log(1/u)\}^2du=5m_n/n$. This bound holds for every sample.
\item \emph{$T_6$.} If $h^T(s,z)\ne0$, some $t<s$ has $b(t)<\delta$, so $b(s)\le b(t)<\delta$. In the tail coordinate $u=b(t)$ (Definition~\ref{def:u}),
  $dH_1\le du$, so $|h^T(s,z)|\le\int_{b(s)}^\delta du/u=\log\{\delta/b(s)\}$. Hence $T_6\le V_n$.
\end{itemize}
Adding, on $G_n(\delta)$,
\[
  X_n\le6(\delta+2\delta+\delta+\delta+10\delta+4\delta)=114\,\delta .
\]

\emph{Step 4 (the good event is likely).} Each of the five conditions defining $G_n(\delta)$ holds with probability tending to $1$ as
$n\to\infty$, for fixed $\delta$:
\begin{itemize}
\item $\Delta_n\to0$ almost surely, by the Glivenko--Cantelli theorem for $\widehat B$, and by the same proof for $\widehat A$ (a monotone function of $s$
  that converges at every $s$ to a continuous limit);
\item $U_n\to0$ almost surely: $g_1=w(1-\rho)/b\ge0$ and $-g_0=w\rho/b\ge0$, both bounded by $1/\delta$, so the functions
  $s\mapsto P_n\{Z'\1(S'\le s)g_1(S')\}$ and $s\mapsto P_n\{Z'\1(S'\le s)(-g_0)(S')\}$ are nondecreasing; they converge at every $s$, almost surely, to
  continuous limits (the strong law; $dH_1$ has no atoms), hence uniformly (the grid argument of the Glivenko--Cantelli theorem);
\item $m_n/n\to P\{b(S)<\delta\}=\delta$ and $V_n\to E[\log^2(\delta/U)\1(U<\delta)]=\delta\int_0^1\log^2(1/v)\,dv=2\delta$ almost surely, by the strong law, as
  $U=b(S)\sim U(0,1)$ under (A2);
\item $\widehat\AP\to\AP$ in probability, by Theorem~\ref{thm:auprc}.
\end{itemize}
So there is $n_0(\delta)$ with $P\{G_n(\delta)\}\ge1-\delta$ for $n\ge n_0(\delta)$, and then
\[
  P(X_n\le114\,\delta)\ge1-\delta .
\]

\emph{Step 5 (conclusion).} Given $\eta\in(0,1)$, take $\delta=\eta/114$. For $n\ge n_0(\delta)$, $P(X_n>\eta)\le\delta<\eta$. Hence $X_n\to0$ in probability.
The number $\delta$ is only a device of the proof: it is chosen after $\eta$, and the decomposition of Step~2 is exact for each choice.
\end{proof}

\end{document}